\pdfoutput=1
\documentclass{article}

\PassOptionsToPackage{table}{xcolor}%
\usepackage{iclr2027_conference,times}

\usepackage[utf8]{inputenc}
\usepackage[T1]{fontenc}
\usepackage{hyperref}
\usepackage{url}
\usepackage{booktabs}
\usepackage{amsmath}
\usepackage{amsfonts}
\usepackage{nicefrac}
\usepackage{microtype}
\usepackage[table]{xcolor}
\usepackage{graphicx}
\usepackage{multirow}
\usepackage{makecell}
\usepackage{placeins}
\usepackage{pifont}
\newcommand{\cmark}{\ding{51}}
\newcommand{\xmark}{\ding{55}}
\newcommand{\pmark}{\ensuremath{\circ}}

\title{RegBench: Source-Grounded Benchmarks for\\Regulatory Cross-Reference Reasoning}

\author{%
  {\small\bfseries Dayi~Song\textsuperscript{1}, Yiqiao~Tang\textsuperscript{1}, Zean~Chen\textsuperscript{2}, Yifu~Hou\textsuperscript{1}, Yixuan~Dou\textsuperscript{1}, Xue~Yu\textsuperscript{3}}\\
  {\small\bfseries Zitian~Gong\textsuperscript{4}, Pengyu~Chen\textsuperscript{4}, Jiawen~Zou\textsuperscript{1}, Jianzhi~Lu\textsuperscript{1}, Deming~Ding\textsuperscript{5}}\\
  {\small\bfseries Xiang~Zha\textsuperscript{1}, Xudong~Xu\textsuperscript{1}, Chenxi~Ma\textsuperscript{1}, Weimin~Tan\textsuperscript{1}, Bo~Yan\textsuperscript{1}}\\[3pt]
  {\normalfont\footnotesize \textsuperscript{1}Fudan University\quad \textsuperscript{2}Georgia Institute of Technology\quad \textsuperscript{3}Peking University}\\
  {\normalfont\footnotesize \textsuperscript{4}Shanghai Jiao Tong University\quad \textsuperscript{5}MiniMax}%
}

\iclrfinalcopy

\usepackage{listings}
\begin{document}
\maketitle
\lhead{Accepted for poster presentation at ICLR 2027}

\begin{abstract}
Compliance work in regulated domains requires tracking cross-references across sections and applying the resulting chain to numeric or categorical decisions.
 Existing benchmarks test long-document retrieval, multi-hop QA and citation-linked retrieval over short statute units, but none grades the complete source-grounded derivation that carries a scenario along a cross-reference chain through long regulatory documents to a verdict.
 We introduce RegBench, a specialised benchmark comprising \textbf{827 expert-level questions grounded in 4{,}766 atomic-fact propositions} from DNV Ship Rules and the U.S. Basel III capital regulation, 12 CFR Part~217.
 Frontier systems reach only \textbf{17--49\%} strict accuracy on DNV and \textbf{17--57\%} on Basel, with clear tier degradation as required context scope increases, and an independent judge from a third vendor preserves 40 of 42 pairwise orderings. With the reader held fixed, two published graph-RAG retrievers do not close the evidence-discovery gap: HippoRAG performs on par with BM25, and GraphRAG's local-search context falls 16--18pp below it on both corpora.
 To scale such evaluations, we present a novel framework that converts regulatory cross-reference graphs into source-grounded QA items with minimal human effort.
 This is achieved through a graph-anchored generation pipeline that samples reference chains to synthesise scenarios, and a calibrated audit (v5d) that bounds quality without expert review of every question.
 Our automated audit agrees with SME annotation on \textbf{99.0\%} of items and \textbf{99.1\%} of atomic facts in a fully audited 200-item DNV pool, and transfers to 12 CFR Part~217 without tuning.
 Together with independently validated answer grading, these results support strict atomic-fact evaluation at benchmark scale.
 Code and data are available at \url{https://github.com/regbench/regbench}.

\end{abstract}

\section{Introduction}
\label{sec:intro}

Regulated industries --- banking, maritime classification, aviation, pharmaceuticals, nuclear licensing, tax and statutory codes --- are governed by codified rules~\citep{frb12cfr217,dnvrules,faa14cfr,fda21cfr,nrc10cfr,uscode}. Complex compliance checks can require tracing references across chapters and combining the cited provisions into a defensible verdict. The benchmarks reviewed below do not directly test this process on regulatory source text.

Question answering (QA) over long technical documents is the natural test of this read-and-derive capability: it requires a model to locate the relevant clauses, follow them through the document, and return an answer grounded in the cited text. But existing QA datasets miss what makes regulatory review hard: an \textbf{extensive chain of cross-references} that the answer must traverse. This chain creates two coupled sub-problems. \textbf{Challenging question generation}: each item must name an applicability anchor, traverse the regulatory graph, and resolve to a verdict that depends on every step. \textbf{Hard annotation}: an expert must verify each derived fact against verbatim source, step by step, a time-consuming process. A model can also land the right verdict while skipping or fabricating steps; strict atomic-fact conjunction grading exposes such unearned credit, at the cost of lower scores and per-step gold labels that scale only with an automated audit.

\begin{figure}[t]
\centering
\includegraphics[width=\linewidth]{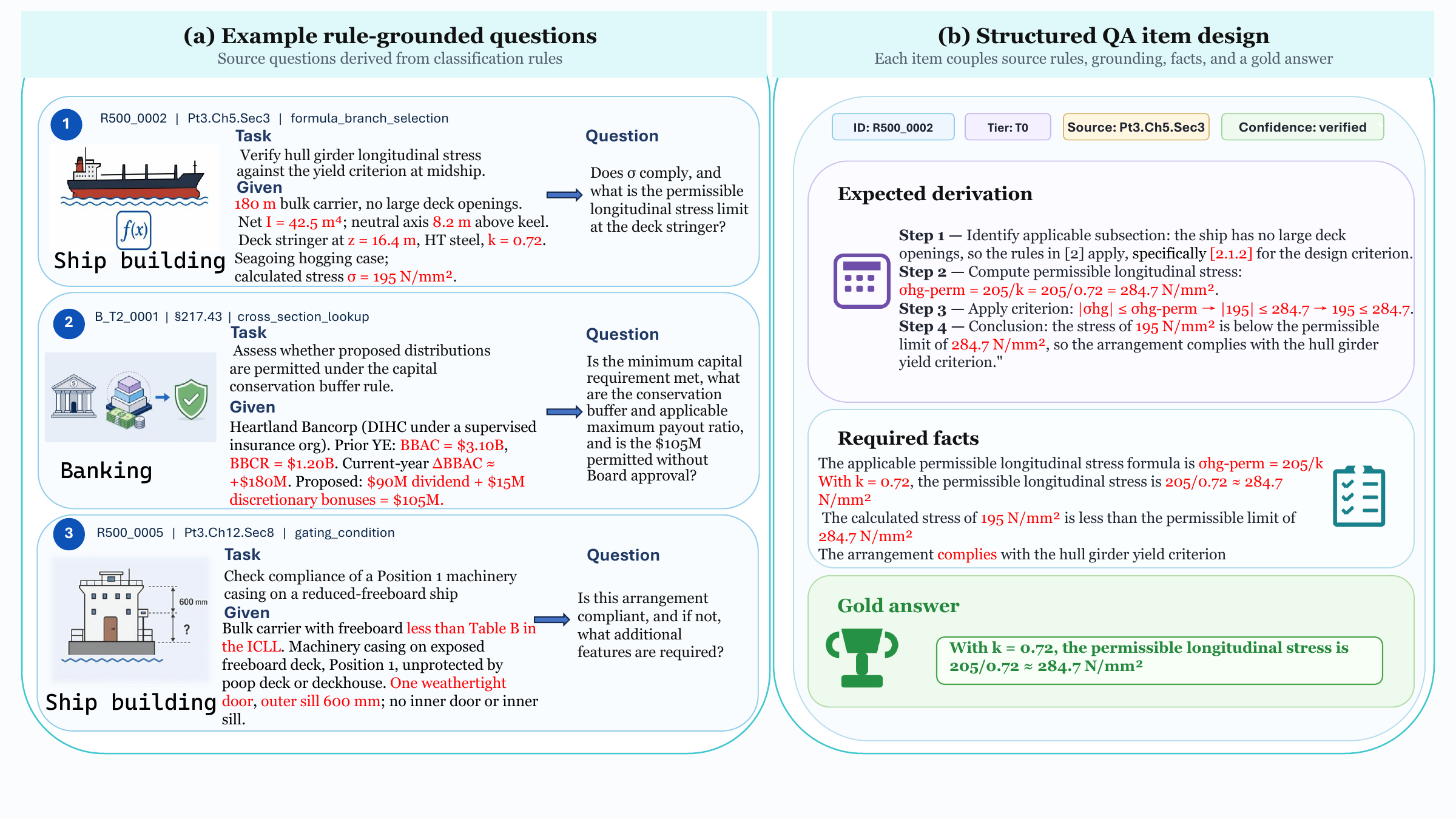}
\caption{Overview of RegBench. The pipeline (\S\ref{sec:method}) extracts the cross-reference graph from a regulatory corpus, samples chains at controlled context scope, synthesises source-grounded scenarios over those chains, and gates the released set through a calibrated selective audit (v5d, \S\ref{sec:v5d}). Each released item is a tuple $(\textit{scenario}, \textit{anchor}, \textit{chain}, \textit{required\_facts}, \textit{verdict})$ scored by strict atomic-fact conjunction; tiers range from local short-context facts to broader cross-reference contexts (T0--T4 on DNV, T0--T3 on Basel, where cross-Part chains exit the Part~217 corpus and are excluded by scope).}
\label{fig:overview}
\end{figure}

We propose \textbf{RegBench} (Figure~\ref{fig:overview}), a regulatory benchmark that addresses each sub-problem directly. For question generation, a graph-anchored \emph{generation pipeline} mirrors regulatory traversal: it samples chains from the corpus' cross-reference graph, LLM-synthesises practitioner-style scenarios over them, and encodes each item as a tuple $(\textit{scenario}, \textit{anchor}, \textit{chain}, \textit{required\_facts}, \textit{verdict})$ scored by strict atomic-fact conjunction, so any missing step breaks the verdict. For annotation, a calibrated \emph{selective audit} (v5d) --- an LLM filter that decomposes each item into per-fact checks and routes flagged items to subject-matter experts (SMEs) for source-grounded repair --- applies locked rules across splits and corpora without retuning. On the held-out DNV TEST split (disjoint from the TRAIN items used to derive v5d) it misses \textbf{0/446} facts on passed items (rule-of-three $\le 0.67\%$), and it agrees with SME re-review on 99.0\% of items and 99.1\% of facts in the combined 200-item DNV pool; the Basel evidence is thinner than DNV's (Appendix~\ref{app:auditcalibration}). Applying the framework to DNV Ship Rules~\citep{dnvrules} and 12 CFR Part~217~\citep{frb12cfr217} yields \textbf{827 questions / 4{,}766 atomic-fact propositions} (546 DNV + 281 Basel). Seven credentialed reviewers source-grounded the flagged items and sampled passes under the v5d-advisory protocol (Appendix~\ref{app:auditcalibration}).
\paragraph{Contributions.}
\begin{itemize}
\item We propose a \textbf{portable graph-anchored generation pipeline} that turns a regulatory corpus' \texttt{xref} graph into chain-anchored, source-grounded QA items; it ports across two regulatory regimes without retuning and extends to implicit, term-based references in civil law (\S\ref{sec:civillaw}).
\item We design a \textbf{calibrated selective audit (v5d)} that gates release quality without per-question expert authoring; its locked rules carry over from a development split to held-out splits and a second corpus without retuning, with a \textbf{0/446} fact-level miss rate (rule-of-three $\le 0.67\%$) on the held-out DNV TEST split.
\item We construct \textbf{RegBench}, with \textbf{827 questions / 4{,}766 atomic-fact propositions} from DNV Ship Rules and 12 CFR Part~217. Frontier accuracy tops out at 17--57\% strict with clear tier degradation, an independent cross-judge preserves 40 of 42 pairwise orderings (\S\ref{sec:independence}), and a gold-chain oracle shows that the deep-tier decline combines missing evidence with a composition cost that persists when the evidence is given (\S\ref{sec:degrade}).
\end{itemize}

\section{Related Work}
\label{sec:related}

 We compare RegBench with representative benchmarks across six construct axes (Table~\ref{tab:prior}; per-row rationale in Appendix~\ref{app:related-rationale}). We then walk through QA-benchmark families and benchmark-validation work in turn.

\paragraph{QA benchmarks.} HotpotQA and related benchmarks study linked evidence and compositional reasoning in open-domain, synthetic-rule, or event-centric settings~\citep{yang2018hotpotqa,trivedi2022musique,tafjord2021proofwriter,li2024meqa}. Benchmarks such as LongBench shift attention to long-context retrieval, stress testing, real documents, and evidence-position effects~\citep{bai2024longbench,an2024eval,hsieh2024ruler,xu2024stress,hui2024uda,ma2024mmlongbench,liu2024lost}. LegalBench and related specialised-domain benchmarks move evaluation into legal, financial, industrial, and other specialised settings~\citep{guha2023legalbench,xie2024finben,jiphantom,li2025industryeqa,han2025coralvqa,xie2026infochartqa}. Concurrent legal and professional benchmarks evaluate open-ended reasoning with expert rubrics~\citep{lee2025legit,akyurek2026prbench,shi2026plawbench}; these examples grade aspects of intermediate reasoning, but do not build items from the explicit cross-reference paths of a statutory corpus. Yet source-to-verdict QA over public regulatory rulebooks remains underexplored, and existing settings do not directly test explicit regulatory chain traversal with source-grounded intermediate-step reconstruction. Conventional conclusion-only grading admits \emph{phantom credit}: a model can land the right verdict while its intermediate steps go unchecked. RegBench addresses this gap by sampling paths through rulebooks, turning them into practitioner-scope applicability questions, grounding the resulting clause-level facts in the source text, and testing the same construction across regulatory domains.

\paragraph{Statute and regulatory QA.} Closest to our setting, recent work models statutes and regulations as citation-linked structures. SearchFireSafety~\citep{chae2026searchfiresafety} builds a citation graph over Korean fire-safety law and evaluates structure-aware retrieval and answering on practitioner consultation questions and on two-hop delegation items posed as multiple choice; RegOps-Bench~\citep{ju2026regops} follows cross-document citations in national R\&D regulations and evaluates citation-closure retrieval and per-rule attribution of answer claims; ObliQA, ObliQA-MP~\citep{gokhan2024rirag,gokhan2025obliqamp} and STARD~\citep{su2024stard} evaluate retrieval and answer generation over regulatory and statutory passages. These settings target consultation: identifying which provisions apply and what they say. RegBench targets specialist verification: the model stands in for the designer or analyst, carries a scenario through a chain of one to four sections to a computed value and verdict, and every intermediate fact of the derivation is graded.

\paragraph{Benchmark validation and judging.} Benchmark practice spans expert-authored evaluation, broad benchmark suites, and executable real-world tasks~\citep{rein2023gpqa,hendrycks2020measuring,srivastava2023beyond,liang2022holistic,mazumder2023dataperf,jimenez2023swe,mialon2023gaia,patwardhan2025gdpval}. Judge-focused work further shows that LLM-based scoring for free-form outputs must itself be checked against objective correctness labels and consistency criteria~\citep{tan2024judgebench,lu2025agentrewardbench,wang2025trustjudge}. These studies show that benchmark quality depends on scoring reliability, not just item difficulty. For regulatory source-to-verdict QA, existing protocols still under-specify trace-level validation, making derivation failures hard to localise. RegBench instead makes defects localisable at the anchor, hop, fact, or verdict level, rather than collapsing them into a single aggregate answer score.

\begin{table}[t]
\caption{Comparison with representative benchmark families. ``Long-doc / real-source input'' requires both a long source document in context and authentic source text; ``audited intermediate-fact keys'' concerns how reference keys are derived, not how answers are scored. \cmark{}: explicit construction/evaluation target; \pmark{}: partial or adjacent coverage; \xmark{}: not explicit.}
\label{tab:prior}
\centering
\scriptsize
\setlength{\tabcolsep}{3.0pt}
\renewcommand{\arraystretch}{1.08}
\resizebox{\linewidth}{!}{%
\begin{tabular}{lcccccc}
\toprule
\makecell[l]{Benchmark} & \makecell{Long-doc /\\real-source\\input} & \makecell{Professional /\\regulated\\domain} & \makecell{Source-defined\\regulatory\\\texttt{xref} chain} & \makecell{Scenario-to-\\verdict\\reasoning} & \makecell{Audited\\intermediate-\\fact keys} & \makecell{Calibrated\\LLM audit /\\judge} \\
\midrule
HotpotQA~\citep{yang2018hotpotqa} & \pmark & \xmark & \xmark & \xmark & \pmark & \xmark \\
RULER~\citep{hsieh2024ruler} & \pmark & \xmark & \xmark & \xmark & \xmark & \xmark \\
UDA~\citep{hui2024uda} & \cmark & \pmark & \xmark & \pmark & \pmark & \xmark \\
MMLongBench-Doc~\citep{ma2024mmlongbench} & \cmark & \xmark & \xmark & \pmark & \pmark & \xmark \\
\midrule
LegalBench~\citep{guha2023legalbench} & \pmark & \cmark & \xmark & \pmark & \pmark & \xmark \\
FinBen~\citep{xie2024finben} & \pmark & \cmark & \xmark & \pmark & \pmark & \xmark \\
PHANTOM~\citep{jiphantom} & \cmark & \cmark & \xmark & \pmark & \pmark & \xmark \\
IndustryEQA~\citep{li2025industryeqa} & \pmark & \cmark & \xmark & \pmark & \pmark & \xmark \\
LEGIT~\citep{lee2025legit} & \xmark & \cmark & \xmark & \cmark & \cmark & \cmark \\
PRBench~\citep{akyurek2026prbench} & \pmark & \cmark & \xmark & \pmark & \pmark & \cmark \\
PLawBench~\citep{shi2026plawbench} & \pmark & \cmark & \xmark & \cmark & \cmark & \cmark \\
SearchFireSafety~\citep{chae2026searchfiresafety} & \pmark & \cmark & \cmark & \pmark & \xmark & \pmark \\
\midrule
JudgeBench~\citep{tan2024judgebench} & \xmark & \xmark & \xmark & \xmark & \pmark & \cmark \\
\midrule
\textbf{RegBench} & \cmark & \cmark & \cmark & \cmark & \cmark & \cmark \\
\bottomrule
\end{tabular}
}
\end{table}

\section{The RegBench method}
\label{sec:method}
The RegBench framework is a reusable pipeline for constructing source-grounded QA benchmarks from regulatory corpora (Figure~\ref{fig:pipeline}). This section defines the task object and framework components, then describes their instantiation on DNV Ship Rules and 12 CFR Part~217.

\subsection{Task formulation}
\label{sec:taskformulation}
RegBench evaluates source-grounded regulatory reasoning: given a scenario and regulatory source context, a model applies the relevant cross-reference chain to derive a numeric or categorical verdict.

A RegBench item is a tuple $(\textit{scenario}, \textit{anchor}, \textit{chain}, \textit{required\_facts}, \textit{verdict})$:
\begin{itemize}
\item \textit{scenario} --- a self-contained natural-language situation (a ship design, a bank capital position, a transaction).
\item \textit{anchor} --- the section in the regulatory corpus where reasoning starts.
\item \textit{chain} --- an ordered list of source units, starting from \textit{anchor}, that must be applied to derive the answer. The chain may remain within a short local clause, span multiple clauses in one section, or require broader cross-section / cross-Part context.
\item \textit{required\_facts} --- atomic facts the answer must contain. Each fact is a verifiable proposition against the verbatim source text.
\item \textit{verdict} --- a numeric value or compliance decision derived from applying \textit{chain} to \textit{scenario}.
\end{itemize}
A model answer is \textbf{strict-correct} only if the grader verifies every proposition in \textit{required\_facts}. An answer that reaches the final verdict but omits an intermediate derivation fact is marked incorrect, since RegBench evaluates source-grounded derivation rather than conclusion-only accuracy. Strict accuracy therefore measures derivation completeness as well as reasoning: a correct but concise derivation that leaves an intermediate fact implicit is not credited.

Appendix~\ref{app:tuplematch} gives a concrete released-item record and maps its JSON fields to this tuple representation.

\subsection{Source graph and construction pipeline}
\label{sec:sourcegraph}
\label{sec:construction}

\begin{figure}[t]
\centering
\includegraphics[width=0.95\linewidth]{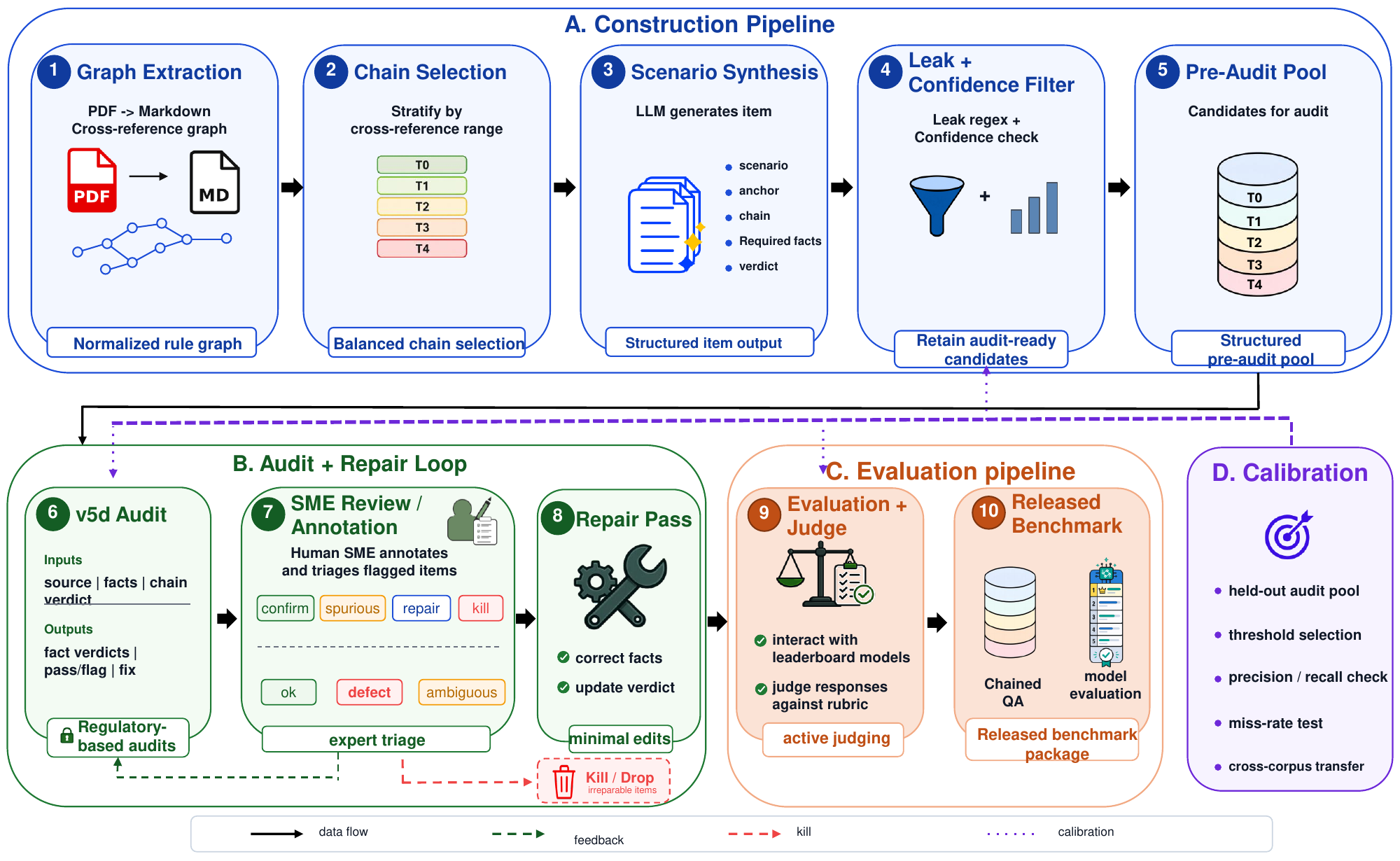}
\caption{RegBench workflow. (A) The construction pipeline extracts a normalised rule graph, samples tier-balanced chains, synthesises structured draft items, filters leakage and unstable candidates, and forms the pre-audit pool. (B) The audit-and-repair loop applies v5d, routes flagged items to SME triage, repairs source-grounded labels when possible, and drops irreparable items. (C) The evaluation pipeline runs model evaluation and answer judging against the released labels. (D) Calibration estimates audit reliability against SME source-grounded review.}
\label{fig:pipeline}
\end{figure}

RegBench first maps each corpus to a directed section graph (Figure~\ref{fig:pipeline}A). Ingestion is corpus-specific: DNV Ship Rules are converted from PDF to section-level markdown with MinerU~\citep{minerU}, while 12 CFR Part~217~\citep{frb12cfr217} uses markdown prepared from the public eCFR text without PDF extraction. The shared graph interface normalises section identifiers (Pt.X.Ch.Y.Sec.Z for DNV; subpart-section-paragraph for Part~217), adds an edge for each section reference matched in the text (on DNV this includes matches in change-history tables and in references to DNV class guidelines; Appendix~\ref{app:limitations}), and samples balanced chains stratified by required context scope. Each sampled chain fixes the intended reasoning path, defines the item's tier, and diversifies anchors across the corpus. Evaluated systems and audits receive only the markdown source (Appendix~\ref{app:ingestion}).

\textbf{Tier definition.} We use a fixed context-scope tier schema: T0 = single-clause local derivation; T1 = single-section derivation requiring a table, formula, conditional branch, or multiple clauses; T2 = cross-section reasoning within the same chapter; T3 = cross-chapter reasoning within the same Part; and T4 = cross-Part or cross-volume reasoning. This schema is corpus-independent, but each corpus realizes only the tiers supported by its in-scope source: DNV uses T0--T4, while 12 CFR Part~217 uses T0--T3 because T4-style cross-Part chains leave the public Part~217 scope and are excluded. The tier labels are context-scope controls, not exact hop-count labels and not claims that same-numbered tiers have identical substantive difficulty across corpora.

For each sampled chain, an LLM generates a schema-constrained tuple from \S\ref{sec:taskformulation}. The scenario must read like a practitioner compliance case: it specifies the relevant ship-design or bank-capital facts, names the decision to be checked, and withholds both the answer and the intended cross-reference path. We reject drafts that leak answer tokens, section identifiers, or path cues into the scenario, since such items would not reflect real compliance review. A chain-visible confidence check then removes uncertain, internally inconsistent, or cue-dependent drafts. The retained tier-diverse pool enters the v5d selective audit in \S\ref{sec:v5d}. Pipeline yields are reported in Appendix~\ref{app:yield}.

\paragraph{Practitioner-scope consultation (DNV).} The DNV question-generation scope (eligible Parts/Chapters, practitioner-relevant chain ranges, scenario parameters such as vessel class, length, and structural element) was set in consultation with practising ship structural designers, anchored to an \emph{independent} structural-design need scope they identified before any item was synthesised. The same scope governs both the question-generation pool and the practitioner-scope (\texttt{full\_context}) evaluation path (\S\ref{sec:setup}), so the benchmark replicates real review usage rather than an LLM-internal notion of which clauses are interesting. Basel scenarios are similarly scoped to bank-capital decisions reviewed in practice but were not validated by an in-the-loop banking practitioner. We treat DNV as the realism anchor and Basel as construction-pipeline portability evidence (Appendix~\ref{app:auditcalibration}).

\subsection{v5d selective audit}
\label{sec:v5d}

v5d is the core quality-control mechanism in RegBench. It is a calibrated selective audit with three parts (Figure~\ref{fig:v5d}, Appendix~\ref{app:v5d-scopes}): an \emph{evidence packet}, \emph{locked defect rules}, and \emph{selective routing}.

\textbf{Evidence packet.} For each generated candidate, v5d receives the sampled \textit{chain}, the corresponding verbatim source clauses, and the item's \textit{required\_facts} (which encode the candidate gold answer). It decomposes the candidate label into per-fact checks and returns per-fact verdicts (\textit{correct}, \textit{incorrect}, \textit{uncertain}, \textit{hallucinated\_citation}), an item-level disposition (\textit{pass}, \textit{flag}), and a fix recommendation (\textit{no\_fix\_needed}, \textit{fix\_answer}, \textit{fix\_question}, \textit{kill\_question}).

\textbf{Locked rules.} The prompt reserves \textit{incorrect} for substantive, verifiable contradictions: a required fact asserts a concrete binding element, the source contains the corresponding element, and the two materially disagree. Ambiguity is resolved conservatively: when unsure whether a fact is wrong, the auditor prefers \textit{correct}, and an item is flagged only for a substantive \textit{incorrect} fact or a \textit{hallucinated\_citation}, never for uncertainty alone. Three guardrails (E1--E3 here, T1--T3 in the prompt) target chart/table row-column mismatches, formula integrity, and default-vs-special-branch errors; each fires only when all its source checks hold, anchoring the audit to regulatory table coordinates, formula operands, and case-tree branches rather than DNV-specific syntax. The rules were locked after SME-audited DNV TRAIN development and applied unchanged to DNV TEST and 12 CFR Part~217 (prompt, guardrails, and derivation in Appendices~\ref{app:prompts}, \ref{app:v5d-scopes}, and~\ref{app:v5d-derivation}).

\textbf{Selective routing.} Items that pass v5d continue through the release pipeline. Flagged items are routed to SME triage for confirmation, repair, or removal. Per-scope verification routines and caught examples are detailed in Appendix~\ref{app:v5d-scopes}.

\subsection{Audit and repair loop}
\label{sec:audit}

The audit-and-repair loop turns v5d-screened candidates into released benchmark items (Figure~\ref{fig:pipeline}B).

\paragraph{SME triage and repair.} Every v5d-flagged item is source-grounded re-reviewed by an SME, who assigns an item disposition in $\{$confirm-defect, spurious-flag, repair, kill$\}$ and per-fact labels in $\{$OK, defect, ambiguous$\}$. Items marked \textit{repair} receive minimal edits to \textit{required\_facts} and/or \textit{verdict}. Items marked \textit{kill} are removed when the ground truth cannot be repaired against the source. Auditors see no model outputs and no leaderboard signal during review. v5d's per-fact reasoning is rendered only on items v5d flagged.

\subsection{Release protocol and calibration summary}
\label{sec:release}
\label{sec:auditcalibration}

We release the post-audit-and-repair items with per-item v5d verdicts (item-level disposition and per-fact reads) and the construction, audit, and evaluation code, together with every contested SME label, the disposition ledger, and the SME-certified perturbed answer keys (Appendix~\ref{app:reproducibility}). Agreeing SME labels stay internal, so the audit slate is not exposed to future re-use (Figure~\ref{fig:pipeline}B--C). Calibration (Figure~\ref{fig:pipeline}D) estimates v5d's operating point on sampled slices, following sampled-validation practice; it does not certify each item of the 827-question / 4{,}766-fact release.

\begin{table*}[t]
\caption{v5d--SME calibration on the headline slices. ``Routed confirmed'': precision on v5d-flagged items; ``v5d missed'': SME-confirmed defects v5d did not flag; item and fact agreement: v5d--SME match rates on the audited slice. Bold: the abstract's headline figure. Other slices and their aggregate: Table~\ref{tab:calibration-full} (Appendix~\ref{app:auditcalibration}).}
\label{tab:calibration}
\centering
\scriptsize
\setlength{\tabcolsep}{3pt}
\renewcommand{\arraystretch}{1.1}
\resizebox{\textwidth}{!}{%
\begin{tabular}{@{}p{0.15\textwidth}p{0.17\textwidth}c c c c c c c@{}}
\toprule
Audit design & Pool & \makecell[c]{Items\\audited} & \makecell[c]{Facts\\audited} & \makecell[c]{v5d\\routed} & \makecell[c]{Routed\\confirmed} & \makecell[c]{v5d\\missed} & \makecell[c]{Item\\agreement} & \makecell[c]{Fact\\agreement} \\
\midrule
\makecell[l]{Full audit\\(pass + routed)} & DNV TRAIN + TEST & 200 & 1{,}117 & 38 & 100\% & 1 & \textbf{99.0\%} & \textbf{99.1\%} \\
\makecell[l]{Routed + 20-pass\\sample} & Part~217 audited slice & 79 & 478 & 59 & 94.9\% & 0 & 96.2\% & 94.77\% \\
\bottomrule
\end{tabular}
}
\end{table*}

Because the DNV row audits passed and routed items alike, it estimates both agreement and the pass-set miss rate. On the held-out DNV TEST split, v5d misses \textbf{0/446} facts on passed items (rule-of-three~\citep{ruleoftree} 95\% upper bound $\le 0.67\%$) and agrees with SME source-grounded re-review on 98.94\% of facts. On the combined 200-item TRAIN$+$TEST pool it reaches \textbf{198/200 = 99.0\%} item-level and \textbf{1107/1117 = 99.1\%} fact-level agreement, with \textbf{97.4\%} recall and \textbf{100\%} precision on SME-flagged items.

Basel uses the locked prompt unchanged: its audited slice (all 59 v5d-routed items plus a 20-item v5d-pass sample) yields 76/79 = 96.2\% item-level and 453/478 = 94.77\% fact-level agreement, with \textbf{0/122} fact-level defects in the pass sample. We treat Basel as transfer evidence rather than a co-equal bounded-release-quality claim. The DNV pilot and selective-routing slices and the four-slice aggregate (97.9\% item-level, 97.4\% fact-level) are discussed with Table~\ref{tab:calibration-full} in Appendix~\ref{app:auditcalibration}.

\subsection{Composition and statistics}
\label{sec:composition}

The released promoted benchmark contains \textbf{827 questions spanning 4{,}766 atomic-fact propositions}, post-audit-and-repair under the \S\ref{sec:release} release pipeline (per-subset counts in Appendix~\ref{app:yield}, Table~\ref{tab:composition}).

DNV Ship Rules (546 released questions: 499 scale + 47 pilot, after 1 scale and 2 pilot items were killed; 3{,}104 facts post-repair) are 5-tier (T0--T4). 12 CFR Part~217 (281 questions, 1{,}662 facts post-repair; 7 items killed) is 4-tier (T0--T3, cross-Part excluded by scope). After the v5d audit pass and repair, the post-audit-and-repair pool is released alongside per-item v5d audit verdicts. Every v5d-flagged item underwent SME source-grounded re-review under the protocol in Appendix~\ref{app:auditcalibration}; contested SME labels, disagreement logs and the disposition ledger are released, and agreeing SME labels are retained internally (\S\ref{sec:release}). The tier schema (\S\ref{sec:taskformulation}) is structural and shared across corpora. What differs is which level of each corpus's native hierarchy fills the schema's \emph{chapter} slot (DNV Chapter; Basel Subpart of Part~217). Cross-corpus claims therefore concern the tier-degradation pattern, not absolute level. Appendix~\ref{app:tier-mapping} documents the per-corpus mapping with concrete chain examples. A representative item appears in Appendix~\ref{app:sampleitem}.

\section{Experiments}
\label{sec:experiments}

\subsection{Setup}
\label{sec:setup}

\paragraph{Models evaluated.} Sonnet 4.6~\citep{sonnet46}, GPT-5.4, GPT-5.6-sol and GPT-5.6-terra~\citep{gpt54,gpt56}, Qwen3.6-Plus~\citep{qwen36plus}, and MiniMax-M2.7~\citep{minimaxm27}, each evaluated under \textbf{practitioner-scope} (\texttt{full\_context}) --- DNV anchor-Part expansion as identified by the consulting ship-design team (\S\ref{sec:construction}), capped at 600K characters; Basel = Part~217 in document order under the same cap. We additionally explore a \textbf{BM25-retrieval} condition (\texttt{bm25+reader}: BM25~\citep{robertson2009bm25} top-10 over the full corpus, fed to a Sonnet 4.6 reader) for \textbf{Sonnet 4.6 only}, as a probe of whether lexical retrieval can substitute for full-context loading, and a \textbf{gold-chain oracle} (\texttt{oracle}: the full text of the anchor and every section on the item's gold chain, in document order, with no retrieval) for Sonnet 4.6, GPT-5.4, GPT-5.6-sol, GPT-5.6-terra and Qwen3.6-Plus, to separate evidence discovery from composition (\S\ref{sec:degrade}). Closed-book runs are reported in Appendix~\ref{app:closedbook}.

\paragraph{Evaluation pools.} We use two complementary pools, both subsets of the released 827-Q / 4{,}766-fact benchmark. (i) The \textbf{scale pool} is the released DNV scale split (499-Q, excluding the 47-Q pilot) plus the full 281-Q Basel release, and is what the leaderboard (\S\ref{sec:frontier}) and tier-degradation analysis (\S\ref{sec:degrade}) report --- seven evaluation methods $\times$ both corpora. (ii) The \textbf{pilot subset} is a 47-Q post-audit-and-repair stratified slice of the DNV release (\texttt{P50\_} prefix; 10/10/10/8/9 items at T0--T4) carrying denser per-fact SME annotation; it is used in \S\ref{sec:strict} to evaluate a broader 13-system panel that adds Anthropic's three-tier capability scale (Opus / Sonnet / Haiku) and three published graph-RAG variants (ArchRAG, HippoRAG, GraphRAG) which would be infeasible to run at scale. The pilot subset also anchors the SME-1 / SME-2 judge calibration described below and the cross-judge replay in Appendix~\ref{app:crossjudge}. All numbers under both pools come from the same Sonnet 4.6 primary judge; leaderboard answers are additionally scored by an independent cross-judge (below).

\paragraph{Prompts, decoding, and effort.} Single-shot, step-by-step reasoning requested (prompts verbatim in Appendix~\ref{app:prompts}); API calls send $\textit{temperature}=0$, $\textit{max\_tokens}=1{,}024$ ($16{,}384$ for \texttt{bm25+reader}); Codex-CLI calls (GPT) send neither; GPT-5.6 effort \texttt{medium} (terra \texttt{high}); GPT-5.4 runs at its default effort (\texttt{high}; none sent). Per-run settings are in Appendix~\ref{app:reproducibility}.

\paragraph{Grading.} Atomic-fact strict conjunction: an answer is correct only if the LLM judge finds every required fact present. The primary judge is Sonnet 4.6. Because Sonnet 4.6 also generates the scenarios and is itself evaluated, every leaderboard answer is re-scored by an independent \textbf{cross-judge}, DeepSeek-v4-pro~\citep{deepseekv4}, which has no other role in the pipeline and is not evaluated; the judge prompt is identical (decoding settings in Appendix~\ref{app:reproducibility}). Both judges are validated against expert annotation on \emph{model outputs}. SME-1 labelled fact presence on \textbf{2{,}453} model-answer fact instances across 12 model--condition pairings; the primary judge agrees with SME-1 at \textbf{99.6\%} (Wilson 95\% CI $99.3\%$--$99.8\%$, Gwet AC1 $=0.994$~\citep{gwet}). A second independent annotator (SME-2), working from the same source and rubric on \textbf{2{,}350} labels, agrees with the primary judge at \textbf{97.5\%} (AC1 $=0.951$) and with SME-1 at \textbf{97.2\%} (AC1 $=0.954$) on the \textbf{1{,}341} shared labels, all in the ``almost perfect'' range of \citet{landiskoch}. The cross-judge agrees with SME-1 and SME-2 at 96.0\% and 94.7\%; its disagreements skew strict (about 3:1), so it scores every system lower, but it ranks them the same way (\S\ref{sec:independence}).

\subsection{Frontier model performance on the promoted DNV release}
\label{sec:frontier}

Strict accuracy on the released DNV ($N=499$) and 12 CFR Part~217 ($N=281$) pools is in Table~\ref{tab:leaderboard}, under both judges. Frontier methods cluster in 36--57\% under the primary judge, above MiniMax-M2.7's 17\% floor. Paired McNemar~\citep{mcnemar} on DNV: GPT-5.6-sol leads (49.3\%) and is distinguishable from Sonnet \texttt{fc} ($p=0.018$) and GPT-5.4 \texttt{fc} ($p<0.001$), but not from BM25+Sonnet ($p=0.058$); BM25+Sonnet, Sonnet \texttt{fc} and GPT-5.4 \texttt{fc} are pairwise indistinguishable ($p>0.10$); GPT-5.6-terra is indistinguishable from all three ($p>0.12$); every system above Qwen3.6-Plus beats it ($p<0.001$; GPT-5.6-terra $p=0.023$), and Qwen3.6-Plus beats MiniMax-M2.7 ($p<0.001$). On Basel, GPT-5.6-sol and BM25+Sonnet are tied ($p=0.92$) and the rest of the ordering recovers. Strict accuracy credits only complete derivations: for every system except MiniMax-M2.7, 26--49\% of strict failures still reach the correct final answer. Scoring the final-answer facts alone (\emph{verdict accuracy}) changes the ordering only within statistically tied groups (Table~\ref{tab:verdict}, Appendix~\ref{app:construct}).

\begin{table}[t]
\caption{Strict accuracy (\%) on the released DNV ($N=499$) and 12 CFR Part~217 ($N=281$) pools under the primary judge (Sonnet 4.6) and the independent cross-judge (DeepSeek-v4-pro), ordered by DNV primary score. Wilson 95\% half-widths are at most $\pm4.4$pp (DNV) and $\pm5.8$pp (Basel); per-cell intervals in Appendix~\ref{app:reproducibility}. \texttt{fc} = practitioner-scope \texttt{full\_context}.}
\label{tab:leaderboard}
\centering
\footnotesize
\setlength{\tabcolsep}{6pt}
\renewcommand{\arraystretch}{1.1}
\begin{tabular}{l cc cc}
\toprule
Model & \textbf{DNV} primary & \textbf{DNV} cross-judge & \textbf{Basel} primary & \textbf{Basel} cross-judge \\
\midrule
GPT-5.6-sol \texttt{fc}   & \textbf{49.3} & \textbf{43.7} & 56.2 & \textbf{52.7} \\
BM25+Sonnet 4.6           & 44.5 & 40.9 & \textbf{56.9} & 49.8 \\
Sonnet 4.6 \texttt{fc}    & 44.1 & 41.5 & 52.0 & 47.0 \\
GPT-5.4 \texttt{fc}       & 43.1 & 39.9 & 45.2 & 37.7 \\
GPT-5.6-terra \texttt{fc} & 40.5 & 36.7 & 49.5 & 43.4 \\
Qwen3.6-Plus \texttt{fc}  & 35.9 & 32.7 & 35.6 & 28.8 \\
MiniMax-M2.7 \texttt{fc}  & 16.6 & 15.0 & 17.1 & 16.7 \\
\bottomrule
\end{tabular}
\end{table}

\subsection{Stable degradation across reasoning tiers}
\label{sec:degrade}

\begin{figure}[t]
\centering
\includegraphics[width=\linewidth,height=0.24\textheight,keepaspectratio]{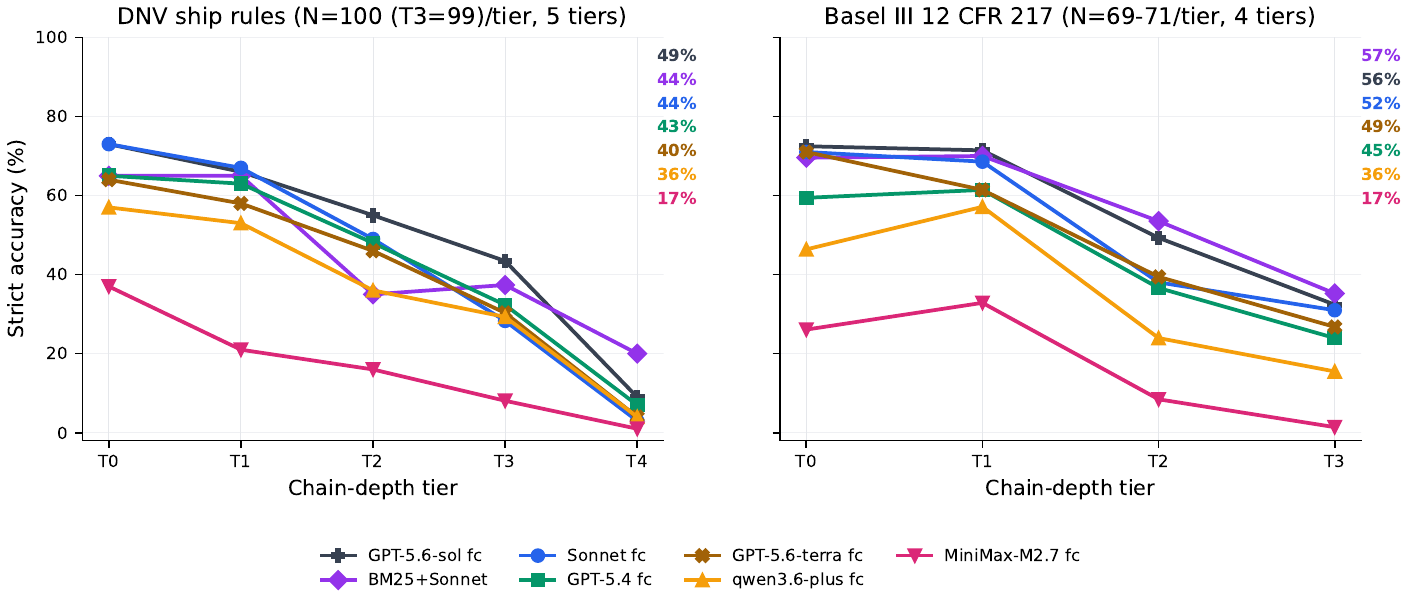}
\caption{Strict accuracy (\%) by chain-depth tier on the released DNV ($N=499$) and 12 CFR Part~217 ($N=281$) pools. Every method drops with tier. BM25+Sonnet overtakes Sonnet \texttt{full\_context} at the hardest tiers. Per-tier denominators: DNV $\{100,100,100,99,100\}$; Basel $\{69,70,71,71\}$. Right-margin labels: overall strict accuracy. \texttt{fc} = \texttt{full\_context}.}
\label{fig:tier-degradation}
\end{figure}

Because T0/T1 items (339 of 780) do not cross sections, we treat these per-tier results, not the aggregate of Table~\ref{tab:leaderboard}, as the measure of cross-reference difficulty. In an expert audit of 120 T2--T4 items (Appendix~\ref{app:construct-hops}), every hop of the gold chain is used by the question in 92\% of DNV and 87\% of Part~217 items, and bears on the final decision in 40\% and 58\%. Strict accuracy shows clear tier degradation on both corpora (Figure~\ref{fig:tier-degradation}): every method drops $\ge 25$pp from its T0 to its hardest tier (Sonnet \texttt{fc} $73{\to}3\%$ on DNV; $71{\to}31\%$ on Basel), with the largest tier-to-tier change in every row downward. Nine of the fourteen rows are strictly monotonic. The other five exhibit small T0$\to$T1 (Basel) or T2$\to$T3 (DNV) upticks ($\le$10.8pp) within Wilson-95\% noise. Rankings shift across tiers: BM25+Sonnet trails Sonnet \texttt{full\_context} at T0/T1 but overtakes it at the hardest DNV tiers (+9pp at T3, +17pp at T4) and at every Basel tier from T1 onwards. This comparison alone does not show that retrieval scales better: BM25 retrieves the complete gold chain for only 15--50\% of DNV T2--T4 items (Table~\ref{tab:bm25}), and every system receives the same practitioner-scope input, capped at 600K characters (about 150K tokens) to fit the 200K-token context window under which Sonnet 4.6 was run, which at DNV T4 does not contain the complete gold chain. The gold-chain oracle below controls for this.

\paragraph{Gold-chain oracle.} The \texttt{oracle} condition removes both retrieval and long-context navigation (Table~\ref{tab:oracle-main}). The deepest-tier collapse partly reflects evidence that was not in the context: DNV T4 rises from 3--9\% to 37--55\% for all five models, and T3 gains 20--31pp (paired McNemar $p\le2{\times}10^{-4}$ at DNV T3 and T4 for every model); at T0--T2 gains are smaller and model-dependent. A significant decline nonetheless remains with the evidence given: DNV falls from 71--81\% at T0 to 37--55\% at T4, and Basel from 65--90\% to 32--65\%. Controlling for required-fact count and gold-context length, tier stays significant (odds ratio 0.86 per tier on DNV, $p=0.036$; 0.68 on Basel, $p=0.001$; item-clustered), also when every oracle input is padded to the same length (Appendix~\ref{app:construct-oracle}). Verdict accuracy, which does not require the rest of the answer key to be stated, also declines with tier (Appendix~\ref{app:construct}), so the decline is not an artefact of longer answer keys. RegBench tiers therefore measure both cross-reference evidence discovery and composition.

\begin{table}[t]
\caption{Strict accuracy (\%) by tier under practitioner-scope full context $\to$ gold-chain oracle (same items, prompt and judge). Significance tests, the fact-count-controlled regression and verdict-level results are in Appendix~\ref{app:construct}.}
\label{tab:oracle-main}
\centering
\scriptsize
\setlength{\tabcolsep}{2.6pt}
\resizebox{\linewidth}{!}{%
\begin{tabular}{l ccccc cccc}
\toprule
& \multicolumn{5}{c}{DNV ($N=499$)} & \multicolumn{4}{c}{Basel ($N=281$)} \\
\cmidrule(lr){2-6}\cmidrule(lr){7-10}
Model & T0 & T1 & T2 & T3 & T4 & T0 & T1 & T2 & T3 \\
\midrule
GPT-5.6-sol   & 73$\to$73 & 66$\to$71 & 55$\to$60 & 43$\to$64 & 9$\to$50 & 72$\to$81 & 71$\to$79 & 49$\to$56 & 32$\to$48 \\
GPT-5.6-terra & 64$\to$71 & 58$\to$57 & 46$\to$49 & 30$\to$53 & 4$\to$37 & 71$\to$65 & 61$\to$61 & 39$\to$34 & 27$\to$42 \\
GPT-5.4       & 65$\to$77 & 63$\to$68 & 48$\to$56 & 32$\to$61 & 7$\to$44 & 59$\to$72 & 61$\to$70 & 37$\to$51 & 24$\to$42 \\
Sonnet 4.6    & 73$\to$81 & 67$\to$85 & 49$\to$66 & 28$\to$60 & 3$\to$55 & 71$\to$90 & 69$\to$84 & 38$\to$70 & 31$\to$65 \\
Qwen3.6-Plus  & 57$\to$72 & 53$\to$61 & 36$\to$41 & 29$\to$52 & 4$\to$41 & 46$\to$74 & 57$\to$71 & 24$\to$37 & 15$\to$32 \\
\bottomrule
\end{tabular}
}
\end{table}

\label{sec:strict}A separate 13-system pilot panel (Appendix~\ref{app:pilot-panel}) extends the comparison to Anthropic's capability scale and three graph-RAG variants~\citep{archrag,hipporag,graphrag}, and surfaces a $\approx$19pp median phantom-credit gap between conclusion-only and strict scoring, i.e.\ derivation detail that conclusion-only scoring does not require. Because the pilot's graph-RAG systems differ in reader as well as retrieval, Appendix~\ref{app:construct-graphrag} also compares graph-RAG retrieval with BM25 on all 499 DNV and 281 Part~217 items under one shared reader.

\subsection{Robustness to the model judge}
\label{sec:independence}

We test whether the leaderboard is robust to the choice of model judge, and to the other models used in construction. The central result is that \textbf{the ranking is the same whichever model judges}: the cross-judge scores every system lower (by 0.4--7.5pp) yet preserves 40 of the 42 pairwise orderings across the two corpora (Kendall $\tau=0.905$ on each), and both exceptions are pairs that are statistically tied under either judge (BM25+Sonnet vs Sonnet \texttt{fc} on DNV, $p>0.10$; GPT-5.6-sol vs BM25+Sonnet on Basel, $p\ge0.48$). The primary judge also shows no preference for its own model's answers: under it, a model from another vendor leads DNV (GPT-5.6-sol, $p=0.018$ against Sonnet \texttt{fc}). The construction side is independent by design: chains are extracted mechanically with no LLM in chain selection, the v5d audit runs a different vendor's model (GPT-5.4) over every Sonnet-generated item, and SMEs verify flagged items against source. Three further checks find no generator self-preference (Sonnet 4.6 still leads on items generated by DeepSeek-v4-pro), no dependence on how answer keys are segmented, and no inflation of audit agreement from SMEs seeing v5d (97.3\% item / 98.9\% fact agreement where v5d output was hidden). Protocols and per-system results are in Appendix~\ref{app:independence} (Table~\ref{tab:independence}).

\subsection{Beyond explicit citations: a civil-law pilot}
\label{sec:civillaw}

The released corpora cite by address (``\S 217.100(b)(1)''); civil codes also refer implicitly, e.g.\ the term \emph{lease} points to the provision that defines it. Implicit references differ from citations in form, not kind: both resolve against a document-derived index and become graph edges, so chain sampling, generation and the v5d audit are unchanged. We extended graph construction to four government-published English civil codes (6{,}630 provisions) with a corpus-specific deterministic parser, and two legal professionals verified the extracted edges on stratified samples (Appendix~\ref{app:civillaw}, Table~\ref{tab:civillaw}). Implicit references (any reference naming no address: defined terms, institutional terms, relative pointers) outnumber citations 1.7:1 to 4.5:1, and 1{,}236 of 2{,}189 two-hop article-to-article chains pass through an implicit edge, so a citation-only graph would miss most of each code's reference structure; resolution errors, concentrated in one sub-article descriptor class, create no false article-to-article edges. On 50 PRC Civil Code items from the unmodified pipeline and the locked v5d prompt, all reviewed by four practising lawyers and judges, v5d raised fact-level doubts on 9, and 35 of the other 41 (85\%, 95\% CI 72--93\%) were judged usable as generated. Strict accuracy leaves headroom (Sonnet 4.6: 62\% with the code in context, 46\% closed-book; GPT-5.4: 38\% / 30\%), but a widely reproduced civil code is partly answerable from memory (DNV closed-book: 0\%), so we treat it as evidence that the construction method carries over, not as a scored split (worked chains in Appendix~\ref{app:civillaw}).

\section{Conclusion}
\label{sec:conclusion}

RegBench evaluates the complete derivation of regulatory cross-reference traversal over long-document contexts --- anchor, chain, atomic facts, verdict --- against verbatim source. Around this construct we build a graph-anchored generation pipeline and a calibrated semi-automated audit (v5d) that ports without retuning across DNV and 12 CFR Part~217, achieving 0/446 fact-level miss rate on passed items and 99.0\%/99.1\% item/fact agreement on the 200-item DNV pool, at $\sim$one-fifth per-item SME re-review cost. Frontier methods reach 17--57\% strict with clear tier degradation, and a gold-chain oracle shows that this decline combines missing evidence with a composition cost that remains when the evidence is given. The ranking does not depend on the models in the loop: an independent judge preserves 40 of 42 pairwise orderings, and the construction method extends to implicit references in civil law. We discuss limitations in Appendix~\ref{app:limitations}; next, we will expand the benchmark's scale and breadth and augment v5d towards a fully automated annotation pipeline.
\label{iclr:maintextend}%
\subsection*{AI use statement}

Generative AI models are documented components of the RegBench artefact and of its evaluation protocol rather than incidental tools: benchmark items are LLM-synthesised over sampled cross-reference chains (\S\ref{sec:sourcegraph}), the v5d selective audit is an LLM audit whose flags route items to expert repair or removal (\S\ref{sec:v5d}--\S\ref{sec:audit}), and model answers are graded by an LLM judge (\S\ref{sec:setup}). Model identities, versions, decoding settings, reasoning effort, and verbatim prompts are given in \S\ref{sec:setup}, Appendix~\ref{app:prompts}, and Appendix~\ref{app:reproducibility}.
In the terms of the ICLR 2027 AI Policy for Authors, we used generative AI tools to \emph{generate synthetic data sets} (item synthesis), \emph{clean and reformat dataset} (the v5d audit and repair loop), \emph{implement methods}, \emph{design or provide feedback on research methodology or experiments}, \emph{support qualitative and thematic data analysis}, and \emph{interpret results}.
We have not used generative AI tools to help develop theoretical models or conceptual frameworks, propose or refine hypotheses, or assist with translation; formulating mathematical claims, providing critical ingredients for proving them, and assisting in the writing of proofs are not applicable to this work.
Additionally, we used generative AI tools to draft parts of the paper, edit the paper to improve readability, summarise and analyse existing literature, create or modify scientific figures, format references, and propose keywords.
We have reviewed all AI-assisted work. Every LLM-synthesised item was released only after the calibrated v5d audit and source-grounded re-review by credentialed subject-matter experts described in \S\ref{sec:v5d}--\S\ref{sec:release} (calibration in Table~\ref{tab:calibration}); the LLM judge was validated against expert labels on model outputs (\S\ref{sec:setup}); AI-assisted code, text, figures, and reference entries were reviewed and revised by the authors, and reported numbers were recomputed from the released artefact.
We take responsibility for the final content of this work, including text, claims or artifacts produced with the aid of generative AI.

\subsection*{Ethics statement}

RegBench is built exclusively from regulatory text: 12 CFR Part~217 is taken from the public eCFR, and the DNV Ship Rules are freely available after DNV registration. The DNV source text is not redistributed; released items carry section identifiers so users can re-fetch and re-extract it themselves (licensing and hosting terms in Appendix~\ref{app:croissant}). Scenarios describe hypothetical ship designs and bank capital positions; the dataset contains no personal or sensitive information (Appendix~\ref{app:datasheet}). No human-subjects research was conducted: expert annotation was source-grounded review of synthetic items by credentialed domain reviewers, who saw no model outputs and no leaderboard signal during item review (\S\ref{sec:audit}). All expert reviewers (the DNV ship-design SMEs and the finance-credentialed Basel reviewers) are members of the research team. The two legal professionals who verified the civil-law reference graphs and the four practising lawyers and judges who reviewed the PRC pilot items (\S\ref{sec:civillaw}) are external to the team. The benchmark is intended for evaluating source-grounded reasoning; it is not regulatory advice and should not be used to automate compliance decisions or to train compliance-decision systems, as recorded in the Croissant responsible-AI fields (Appendix~\ref{app:croissant}). The work received no external funding, and the authors declare no competing interests.

\subsection*{Reproducibility statement}

The evaluated models, decoding settings, reasoning-effort levels, context conditions, and grading protocol are specified in \S\ref{sec:setup}, with the full prompt templates in Appendix~\ref{app:prompts} and per-run reasoning-effort and decoding settings in Appendix~\ref{app:reproducibility}. The released artefact (\url{https://github.com/regbench/regbench}) contains the 827-item / 4{,}766-fact pool, the locked v5d audit prompt and driver (Appendix~\ref{app:v5d-derivation}), per-item v5d verdicts, the judge prompt and a stand-alone strict-conjunction grader, the construction and evaluation source code, the PDF-to-markdown ingestion driver (Appendix~\ref{app:ingestion}), MLCommons Croissant metadata (Appendix~\ref{app:croissant}), and a manifest with file checksums and model-version metadata (Appendix~\ref{app:reproducibility}). For independent checking of the calibration and scoring claims it also contains the SME-vs-v5d and SME-vs-judge disagreement logs, the disposition ledger, per-fact judge verdicts for every evaluated system, and the SME-certified perturbed answer keys with a script that recomputes Table~\ref{tab:keysens} (Appendix~\ref{app:reproducibility}). The GPT-5.6 runs follow the same protocol (\S\ref{sec:setup}); the cross-judge re-scoring of all leaderboard answers and the other robustness checks are described in \S\ref{sec:independence} and Appendix~\ref{app:independence}, the three-judge pilot replay in Appendix~\ref{app:crossjudge}, and the civil-law pilot protocol in Appendix~\ref{app:civillaw}. The expert annotation protocol and all calibration statistics are given in \S\ref{sec:release} and Appendix~\ref{app:auditcalibration}; a worked released item and its JSON field mapping appear in Appendices~\ref{app:sampleitem} and~\ref{app:tuplematch}; a datasheet is provided in Appendix~\ref{app:datasheet}.

\newpage
\label{iclr:refsstart}%

\newpage
\appendix
\label{iclr:appendixstart}%

\section{Related-work comparison rationale}
\label{app:related-rationale}

Table~\ref{tab:prior-rationale} gives the row-level rationale for Table~\ref{tab:prior}. The six marks in each row follow the Table~\ref{tab:prior} column order: long-document / real-source input, professional or regulated domain, source-defined regulatory \texttt{xref} chain, scenario-to-verdict reasoning, audited intermediate-fact keys, and calibrated LLM audit / judge.

\begin{table}[h]
\centering
\scriptsize
\setlength{\tabcolsep}{4pt}
\renewcommand{\arraystretch}{1.12}
\begin{tabular}{p{0.19\textwidth} c p{0.67\textwidth}}
\toprule
\textbf{Benchmark} & \textbf{Marks} & \textbf{Rationale} \\
\midrule
HotpotQA~\citep{yang2018hotpotqa} & \makecell{\pmark{} \xmark{} \xmark{}\\ \xmark{} \pmark{} \xmark{}}
& Wikipedia multi-hop QA with sentence-level supporting facts, adjacent to real-source QA and trace supervision. It is not a professional regulatory benchmark, does not construct items from regulatory cross-reference chains, and does not evaluate source-to-verdict compliance reasoning or calibrated LLM audit. \\
RULER~\citep{hsieh2024ruler} & \makecell{\pmark{} \xmark{} \xmark{}\\ \xmark{} \xmark{} \xmark{}}
& A synthetic long-context stress test with controllable sequence length and task complexity. It probes long-context behaviour, but not real regulatory sources, professional-domain rule application, source-defined cross-reference traversal, trace validation, or audit. \\
UDA~\citep{hui2024uda} & \makecell{\cmark{} \pmark{} \xmark{}\\ \pmark{} \pmark{} \xmark{}}
& A real-world document-analysis and RAG benchmark with expert QA over raw documents, including adjacent professional domains. Its questions can require complex document grounding, but the construction is not based on regulatory \texttt{xref} chains and does not enforce RegBench-style atomic-fact trace validation or calibrated audit. \\
MMLongBench-Doc~\citep{ma2024mmlongbench} & \makecell{\cmark{} \xmark{} \xmark{}\\ \pmark{} \pmark{} \xmark{}}
& A real long-PDF document-understanding benchmark with expert-labelled questions and cross-page evidence. It is adjacent to scenario reasoning and evidence validation, but it is not a professional or regulated-domain benchmark, and it does not target regulatory cross-reference chains or calibrated audit. \\
\midrule
LegalBench~\citep{guha2023legalbench} & \makecell{\pmark{} \cmark{} \xmark{}\\ \pmark{} \pmark{} \xmark{}}
& A legal-reasoning benchmark authored by legal experts, including rule application and legal judgement tasks. It partially overlaps with source-grounded legal reasoning, but items are not generated from a public regulatory rulebook's explicit \texttt{xref} graph and are not graded by strict required-fact reconstruction. \\
FinBen~\citep{xie2024finben} & \makecell{\pmark{} \cmark{} \xmark{}\\ \pmark{} \pmark{} \xmark{}}
& A broad financial benchmark that includes a regulations-QA subset and other financial tasks. It is professional-domain and partially adjacent to regulatory QA, but it is not a chain-anchored source-to-verdict benchmark and does not use source-defined regulatory \texttt{xref} traversal or atomic-fact conjunction. \\
PHANTOM~\citep{jiphantom} & \makecell{\cmark{} \cmark{} \xmark{}\\ \pmark{} \pmark{} \xmark{}}
& A financial long-context QA hallucination-detection benchmark over source documents. It explicitly targets professional-domain source faithfulness, but its construct is faithful-vs-hallucinated QA rather than regulatory rule-chain application with clause-level required facts. \\
IndustryEQA~\citep{li2025industryeqa} & \makecell{\pmark{} \cmark{} \xmark{}\\ \pmark{} \pmark{} \xmark{}}
& An embodied QA benchmark for safety-critical industrial scenarios. It is professional-domain and adjacent to scenario-level safety reasoning, but its evidence is visual and embodied rather than regulatory source text; it does not define a regulatory \texttt{xref} chain or source-fact audit protocol. \\
LEGIT~\citep{lee2025legit} & \makecell{\xmark{} \cmark{} \xmark{}\\ \cmark{} \cmark{} \cmark{}}
& Legal judgment prediction with reasoning traces scored against issue-tree rubrics derived from court decisions. It supplies expert intermediate keys and validates its LLM judge against two groups of licensed lawyers (Krippendorff's $\alpha$ up to 0.74), but the input is case facts without the statutory text, items are not built from a rulebook's cross-reference graph, and scoring awards partial credit (about half of the points for the final order). \\
PRBench~\citep{akyurek2026prbench} & \makecell{\pmark{} \cmark{} \xmark{}\\ \pmark{} \pmark{} \cmark{}}
& Open-ended professional deliverables (legal and finance) graded with large expert-written rubrics and weighted partial credit. Its LLM judge is selected by agreement with two experts on 101 tasks (Cohen's $\kappa \approx 0.60$, on par with expert--expert agreement). Reference texts are prepended for only a subset of tasks, rubrics mix required facts with instruction-following, practical-utility, and uncertainty-handling criteria, and no item requires traversing explicit cross-references through a codified rulebook. \\
PLawBench~\citep{shi2026plawbench} & \makecell{\pmark{} \cmark{} \xmark{}\\ \cmark{} \cmark{} \cmark{}}
& Rubric-scored simulation of real-world legal-practice workflows. Most items (750 of 850) are case analyses from facts to a legal conclusion, with expert reference answers that list the required case facts, reasoning steps, and statutes, and its LLM judge is selected by correlation with three legal experts. Its inputs are short task materials adapted from real cases rather than a statutory corpus to be traversed, and rubric scoring is weighted rather than a conjunction over source-derived intermediate facts. \\
SearchFireSafety~\citep{chae2026searchfiresafety} & \makecell{\pmark{} \cmark{} \cmark{}\\ \pmark{} \xmark{} \pmark{}}
& Statute-centric legal QA over Korean fire-safety law (131 statutes, 4{,}467 articles) with citation edges from official hyperlinks and a parser, so its chains are source-defined. Practitioner consultation questions with official answers are scored by retrieval metrics and a human-validated LLM judge; synthetic items follow exactly one delegation edge (two hops) and are answered as multiple choice. Models see retrieved or gold documents rather than a long source in context, and no intermediate facts or computed verdicts are graded. \\
\midrule
JudgeBench~\citep{tan2024judgebench} & \makecell{\xmark{} \xmark{} \xmark{}\\ \xmark{} \pmark{} \cmark{}}
& A benchmark for evaluating LLM-based judges using objectively labelled answer pairs. It directly targets judge reliability and is adjacent to factual correctness checking, but it is not a document, professional-regulatory, cross-reference, or source-to-verdict benchmark. \\
\textbf{RegBench} & \makecell{\cmark{} \cmark{} \cmark{}\\ \cmark{} \cmark{} \cmark{}}
& RegBench explicitly uses public regulatory source text, professional compliance scenarios, source-defined \texttt{xref} chains, scenario-to-verdict reasoning, strict required-fact reconstruction, and a calibrated LLM audit calibrated against SME source-grounded re-review. \\
\bottomrule
\end{tabular}
\caption{Rationale for the comparison marks in Table~\ref{tab:prior}. Each mark tuple follows the column order of Table~\ref{tab:prior}; \cmark{} indicates an explicit construction/evaluation target, \pmark{} indicates partial or adjacent coverage, and \xmark{} indicates that the property is not explicit.}
\label{tab:prior-rationale}
\end{table}

\section{Audit calibration protocol and detailed results}
\label{app:auditcalibration}

Calibration measures the v5d operating point rather than adding another construction step. We report calibration in two registers: (1) a \emph{primary} fact-level-blind miss rate on v5d-passed items, and (2) \emph{anchored} item-level and fact-level agreement on the full audit pool, where SMEs see v5d's item-level disposition as an advisory hint and v5d's cited clauses are visible during disputed-item re-review. The two registers carry different evidential weight; we keep them separate.

\begin{table*}[h]
\caption{v5d--SME calibration on all four disjoint audit slices (full version of Table~\ref{tab:calibration}). ``Routed confirmed'' is precision on the v5d-flagged subset; ``v5d missed'' counts SME-confirmed defects v5d failed to flag; ``Item agreement'' and ``Fact agreement'' are v5d--SME match rates on the audited slice. The bolded 99.0\% / 99.1\% on DNV TRAIN+TEST is the abstract's headline calibration figure. The Aggregate row sums numerators and denominators across body rows; dashes mark quantities not available for that audit design.}
\label{tab:calibration-full}
\centering
\scriptsize
\setlength{\tabcolsep}{3pt}
\renewcommand{\arraystretch}{1.1}
\resizebox{\textwidth}{!}{%
\begin{tabular}{@{}p{0.15\textwidth}p{0.17\textwidth}c c c c c c c@{}}
\toprule
Audit design & Pool & \makecell[c]{Items\\audited} & \makecell[c]{Facts\\audited} & \makecell[c]{v5d\\routed} & \makecell[c]{Routed\\confirmed} & \makecell[c]{v5d\\missed} & \makecell[c]{Item\\agreement} & \makecell[c]{Fact\\agreement} \\
\midrule
\makecell[l]{Full audit\\(pass + routed)} & DNV pilot & 49 & 277 & 9 & 77.8\% & 1 & 93.9\% & 98.2\% \\
\makecell[l]{Full audit\\(pass + routed)} & DNV TRAIN + TEST & 200 & 1{,}117 & 38 & 100\% & 1 & \textbf{99.0\%} & \textbf{99.1\%} \\
\makecell[l]{Routed + 20-pass\\sample} & Part~217 audited slice & 79 & 478 & 59 & 94.9\% & 0 & 96.2\% & 94.77\% \\
\makecell[l]{Selective routing\\only} & DNV selective audit split & 46 & 271 & 46 & 100\% & -- & 100\% & 94.5\% \\
\midrule
\textbf{Aggregate} & union of audit slices & 374 & 2{,}143 & 152 & 96.7\% & 2 & 97.9\% & 97.4\% \\
\bottomrule
\end{tabular}
}
\end{table*}

\paragraph{DNV protocol.} Calibration uses a held-out 100-question DNV TEST split, fully SME-audited end-to-end. SME-1 (session A) and SME-3 (session B), two of the three DNV ship-design SMEs, independently annotate every item (60 each with a 20-item shared overlap for inter-annotator agreement). The annotation interface shows v5d's item-level verdict as an advisory hint; v5d's per-fact reasoning is rendered only on flagged items, so per-fact judgements on v5d-passed items are independent of audit flagging at the fact level. The combined DNV audit pool spans 200 items: this 100-Q TEST split plus a 100-Q SME-3 development subset (TRAIN) on which the rules were originally derived. For the development subset, a pre-rejudge canonical audit was followed by a fresh SME re-review of v5d/canonical disagreements with v5d's cited source clauses visible. The cycle is evidence-exposed but not deferential: on an SME-1 pilot disputed slice, SMEs overruled v5d-suspect verdicts after checking the source and independently flagged additional defects among facts v5d had labelled correct.

\paragraph{Primary miss-rate estimate.} On the held-out DNV TEST split, v5d's miss rate on the 446 facts of v5d-passed items is \textbf{0/446} (rule-of-three~\citep{ruleoftree} 95\% upper bound $\le 0.67\%$). On the reviewer-A v5d-passed Basel sample, the miss rate is \textbf{0/122} fact-level defects (Basel-specific rule-of-three $\le 2.5\%$). On DNV, per-fact judgements on v5d-passed items are made without v5d's per-fact reasoning visible (interface contract), so the per-fact-blind property is structural, not promised; the Basel review interface showed v5d's per-fact verdicts and reasons on every fact, so the Basel figure is not per-fact blind (Table~\ref{tab:visibility}).

\paragraph{Anchored DNV agreement.} On TEST, v5d's per-fact reads vs SME source-grounded re-review agree on 561/567 = 98.94\% facts; inter-annotator $\kappa = 0.77$ item / $0.905$ fact on the 20-item shared overlap. Across the combined 200-item DNV audit pool, item-level agreement with final SME annotation is \textbf{198/200 = 99.0\%}, fact-level agreement is \textbf{1107/1117 = 99.1\%}, recall \textbf{38/39 = 97.4\%}, precision \textbf{38/38 = 100\%}. The disputed-slice re-review is empirically non-deferential: on an SME-1 pilot disputed slice, SMEs overruled three of v5d's nine suspect verdicts after consulting the cited clauses and independently flagged six additional defects among facts v5d had labelled correct (pre-rejudge snapshot detail in Appendix~\ref{app:yield}).

\paragraph{Cross-corpus protocol (12 CFR Part~217).} The locked v5d prompt is applied to the 288-item Basel pool at the same matched pipeline as DNV TEST (xhigh reasoning effort, broad source loading). Four finance-credentialed reviewers (A--D) audit the Basel v5d outputs. The v5d-flagged set is redistributed across reviewers B--D at 23/22/22 slots, with four shared items (one per tier, T0--T3) rated by all three for inter-annotator agreement. A separate 20-item stratified sample (5 per tier, T0/T1/T2/T3) of v5d-passed items is audited by reviewer A, paralleling the DNV TEST v5d-pass-set audit, to extend the v5d-pass audit onto Basel.

\paragraph{Basel cross-corpus port.} We frame Basel as evidence that the audit ports to a second regulatory corpus without retuning, not a co-equal bounded-release-quality claim: the Basel evidence is thinner than the DNV evidence and we do not pool the pass-set miss rates as a single corpus-agnostic bound. v5d flags 59/288 Basel items at a tier-monotonic rate; SME re-review by reviewers B--D confirms \textbf{56/59 = 94.9\%} as fact-level defective (49 repair, 7 kill, 3 spurious flags). On the audited slice (59 v5d-flagged + 20 v5d-passed), item / fact agreement with v5d is \textbf{76/79 = 96.2\%} / \textbf{453/478 = 94.77\%}. B/C/D inter-annotator stability on the 4-item shared overlap is Gwet's AC1 = $0.54$ (small-$n$ stability stat, not transfer evidence: C$\leftrightarrow$D 4/4, B$\leftrightarrow$C and B$\leftrightarrow$D 2/4 each --- B more lenient than the C/D consensus).

\paragraph{Secondary slices and aggregate.} The selective-routing slice (DNV selective audit split) reports agreement on the routed subset only --- v5d-passed items are not exhaustively SME-reviewed --- so its 100\% item agreement and 94.5\% (256/271) fact agreement are computed over a slice that is enriched for defects by construction and are not directly comparable to the full-audit rows (DNV pilot and DNV TRAIN+TEST). The 15 fact-level mismatches there all go in one direction (v5d marked the fact \texttt{correct}/\texttt{uncertain}, SME marked it \texttt{defect}/\texttt{ambiguous}), reflecting v5d's design conservatism: even within items v5d flags, individual facts can still be under-flagged. The Aggregate row of Table~\ref{tab:calibration-full} sums numerators and denominators across the four disjoint audit slices (366/374 = 97.9\% item-level; 2{,}088/2{,}143 = 97.4\% fact-level). We report this as a supplementary cross-corpus count.

\paragraph{Cross-vendor protocol (pilot-scope).} A vendor-swap of the v5d audit on the 49-question dense pilot replays the locked v5d prompt with Claude Sonnet against the GPT-5.4-xhigh primary. Sonnet runs at \texttt{medium} reasoning effort (deterministic decoding, $\textit{temperature}=0$). The asymmetry --- primary at \texttt{xhigh}, secondary at \texttt{medium} --- is a deliberately weaker secondary-compute regime. The replay tests whether v5d's flag-set survives a weaker compute regime under a different vendor, not whether the two engines are equivalent on defect-detection sensitivity. The replay agrees on 43/49 dispositions (Cohen's $\kappa = 0.45$); all 6 disagreements are GPT-5.4-flag / Sonnet-pass, so Sonnet's flag-set is a subset of the primary's --- consistent with compute-dependent sensitivity, not vendor idiosyncrasy.

\section{Limitations}
\label{app:limitations}

\paragraph{Benchmark, not solver.} RegBench is positioned as a benchmark, not a method that closes the regulatory-reasoning gap. The released gap (17--49\% strict on DNV, 17--57\% on Basel, clear tier degradation across all evaluated systems) is the open problem the benchmark exposes; v5d is a calibrated quality gate for benchmark construction, not a deployment-grade reasoning system.

\paragraph{Construct scope.} RegBench operationalises a deliberately narrow construct: traversal of explicit cross-references in verbatim source text. On DNV, the reference matcher also reads each chapter's change-history table and resolves references into separate DNV class guidelines to the Rules section with the same number, so a minority of the released chain hops do not correspond to an operative cross-reference in the source. In the expert hop audit (Appendix~\ref{app:construct-hops}), most sampled hops of this kind were still labelled necessary or side part only. A future release will restrict edge extraction to operative text. The civil-law pilot (\S\ref{sec:civillaw}) shows the construction extends to implicit, term-based references, but the released items contain none. It does not test implicit obligations, open-textured interpretation, versioning, or adversarial ambiguity. Construction also under-represents table-heavy deep-chain items: the generation confidence check rejects 169 of 681 DNV candidates, 162 of them at T2--T4, and rejected candidates reference tables more often than retained ones, whereas exception- and condition-heavy candidates are not disproportionately rejected (Table~\ref{tab:rejected}); the audit-and-repair loop removed only 10 items and repaired rather than removed most table defects. The two corpora cover marine engineering and financial regulation; transfer to pharmaceutical, aviation, tax, or non-English regimes is not demonstrated. The construction pipeline and v5d prompt apply unchanged across corpora, so broader coverage is bounded by audit budget rather than methodological rewrite.

\paragraph{Scale and transfer.} The release contains 827 questions / 4{,}766 atomic-fact propositions, which is modest relative to concept-recall benchmarks. Source-grounded chain construction with SME audit is expert-intensive per item, and we traded scale for verified quality. Per-tier counts (99--100 per tier on DNV, 69--71 on Basel) are adequate for the degradation analyses in \S\ref{sec:degrade}/\S\ref{sec:strict}; cross-corpus comparison rests on pattern, not absolute level. The Basel evidence in \S\ref{sec:auditcalibration} is meaningfully thinner than DNV (smaller audited slice, smaller v5d-pass audit, small inter-annotator overlap) and is treated as evidence that the audit ports to a second corpus, not as a co-equal bounded-release-quality measurement.

\section{Construction yield and pre-audit baseline}
\label{app:yield}

\begin{table}[h]
\caption{Released RegBench composition. Item and atomic-fact counts per subset, with the subset's role in the paper. Items dropped during SME re-review are noted in the role column. The release totals 827 items / 4{,}766 atomic-fact propositions.}
\label{tab:composition}
\centering\footnotesize
\setlength{\tabcolsep}{5pt}
\renewcommand{\arraystretch}{1.1}
\begin{tabular}{@{}p{0.24\linewidth}cc p{0.50\linewidth}@{}}
\toprule
Subset & Items & Atomic facts & Role \\
\midrule
DNV scale ({\tt R500\_/F500\_}) & 499 & 2{,}835 & scale evaluation, audit calibration (TRAIN/TEST splits); 1 item (F500\_0129) killed during SME re-review \\
DNV dense pilot ({\tt P50\_}) & 47 & 269 & dense judge-calibration subset (12 model--cond.\ pairings); 2 items killed during SME re-review \\
12 CFR Part~217 & 281 & 1{,}662 & cross-corpus transfer demonstration; 7 items killed during Basel audit \\
\midrule
\textbf{Total} & \textbf{827} & \textbf{4{,}766} & \\
\bottomrule
\end{tabular}
\end{table}

\paragraph{DNV Ship Rules.} Graph extraction from the DNV PDFs yields 182{,}582 cross-reference chains for the T2--T4 tiers; T0/T1 candidates are sampled from section-local sources. Of 681 generated items, the confidence gate rejects 169 (24.8\%), leaving 512; the leak regex rejects 1 further item (\texttt{F500\_0151}) that the gate had passed, leaving 511; we trim 11 items (2.2\%) to balance per-tier counts at 100 each, yielding a 500-item pre-audit pool ($681 - 169 - 1 - 11 = 500$). The leak regex's overall rejection rate on generated items is 0.15\%.

\paragraph{From audit to release.} Table~\ref{tab:attrition} gives the v5d flags on each audited slice and how SMEs disposed of them. On the full DNV pool v5d flags 84 of the 500 scale items (16.8\%) and 9 of the 49 pilot items; on Basel it flags 59 of 288 (20.5\%). Twelve Basel candidates were removed before the audit (300 $\to$ 288). Across the 837-item pre-audit pool (500 DNV scale, 49 pilot, 288 Basel) SMEs removed 10 items as non-repairable (1 DNV scale item, \texttt{F500\_0129}; 2 pilot items; 7 Basel items), leaving the 827 released (499 + 47 + 281). A typical E1 repair: in \texttt{R500\_0036} a required fact read $C_{YR} = -1$ for load case BSR-1P, whereas DNV Pt3.Ch4.Sec2 Table~11 gives $C_{YR} = 1$; the $-1$ belongs to the adjacent $C_{YG}$ row. The SME corrected the fact against the table and the item was released.

\begin{table}[h]
\caption{v5d flags and SME dispositions on the audited slices. A DNV flag counts as confirmed if either TEST annotator marked the item defective; requiring both gives 37/38 (the annotators split on \texttt{R500\_0433}).}
\label{tab:attrition}
\centering
\scriptsize
\setlength{\tabcolsep}{4pt}
\begin{tabular}{l c c c c c c}
\toprule
Audited slice & Items & v5d-flagged & Confirmed defective & Repaired & Removed & Spurious \\
\midrule
DNV TRAIN + TEST & 200 & 38 & 38/38 (100\%) & --- & --- & 0 \\
12 CFR Part~217 (locked prompt) & 288 & 59 (20.5\%) & 56/59 (94.9\%) & 49 & 7 & 3 \\
\bottomrule
\end{tabular}
\end{table}

\paragraph{Pre-audit calibration baseline.} To anchor the v5d calibration row in Table~\ref{tab:calibration}, an SME (SME-3) conducts a blinded source-backed audit on a 100-question stratified development subset of the pre-audit pool. On this subset the pre-audit measurements are 526/564 = 93.3\% fact-level GT accuracy [Wilson 95\% CI 90.9--95.1\%~\citep{wilson}]; 88/100 strict-correct; 12 items with at least one fact-level fail flag. These are the inputs the audit operates on.

\paragraph{Pre-rejudge snapshot of the combined DNV audit pool.} A pre-rejudge snapshot of v5d-vs-canonical-SME on the combined 200-item DNV audit pool gives item-level agreement $191/200 = 95.5\%$, recall $31/33 = 93.9\%$, precision $31/38 = 81.6\%$. Source-grounded re-review of the nine snapshot disagreements confirmed seven v5d-flag/SME-pass items as fact-level defective --- defects the initial audit had missed and v5d had caught --- which raises the post-rejudge agreement reported in \S\ref{sec:release} to $198/200 = 99.0\%$. The two residual disagreements are R500\_0129 (v5d-pass / SME-flag, OCR-damaged source --- a confirmed v5d miss) and F500\_0051 (SME-3 noted partial topical overlap; all six facts SME-pass and v5d-pass, excluded from the recall denominator). The snapshot characterises initial canonical-audit error rather than v5d shortfall.

\section{v5d failure-mode guardrails (E1, E2, E3)}
\label{app:v5d-scopes}

\begin{figure}[h]
\centering
\includegraphics[width=1\linewidth,height=0.5\textheight,keepaspectratio]{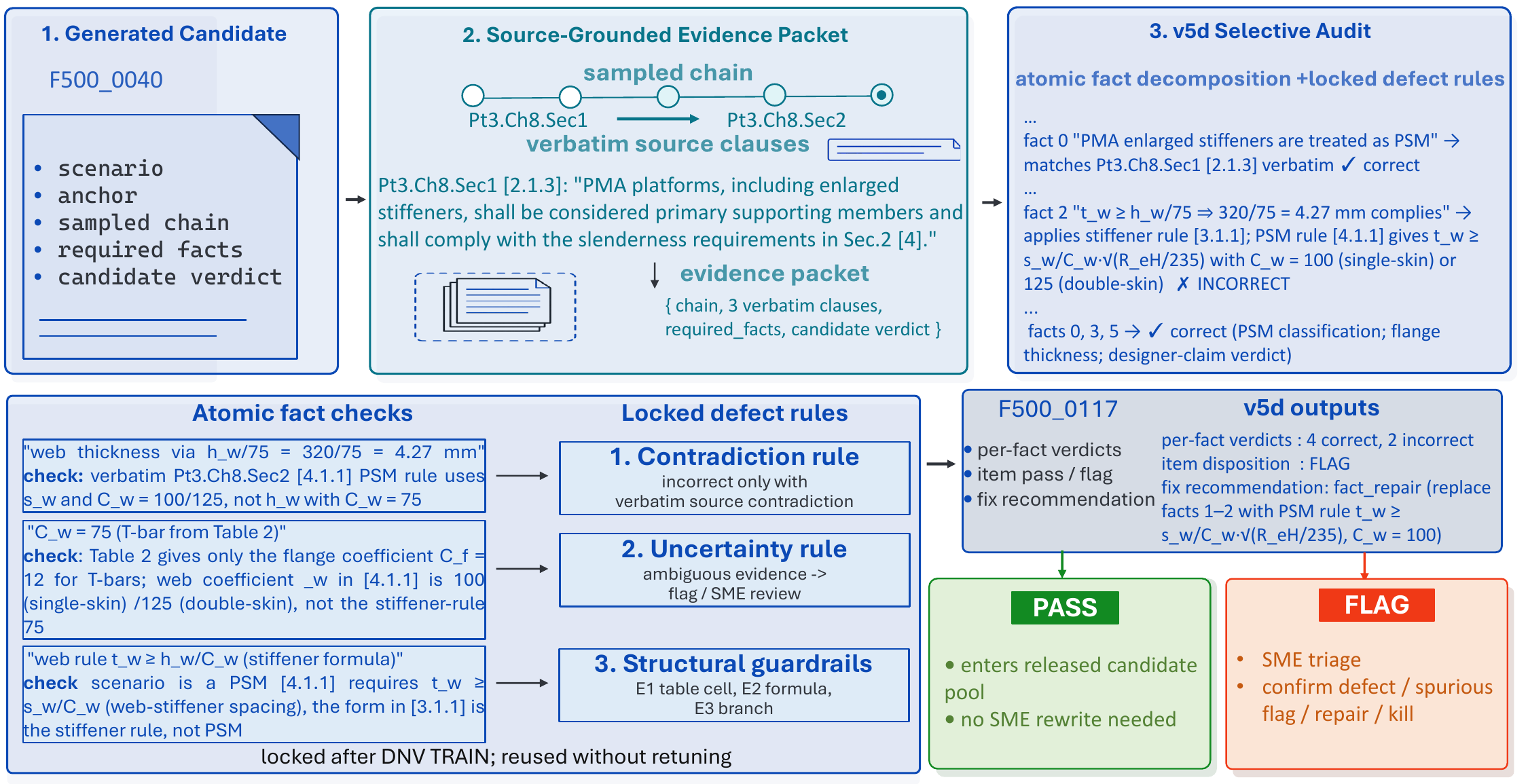}
\caption{v5d selective audit design. v5d assembles chain-selected source evidence for each generated candidate, decomposes the gold label into atomic fact checks, applies locked source-grounded defect rules, and selectively routes flagged items to SME triage and repair before release.}
\label{fig:v5d}
\end{figure}

The locked v5d audit prompt (\S\ref{sec:v5d}) carries three failure-mode guardrails (E1: chart / table row-column mismatch; E2: formula integrity; E3: default-vs-special branch error). Table~\ref{tab:v5d-scopes-app} documents each scope, its verification routine, and a caught example from the released DNV pool.

\begin{table}[!htbp]
\centering
\small
\setlength{\tabcolsep}{4pt}
\renewcommand{\arraystretch}{1.15}
\begin{tabular}{p{0.13\textwidth} p{0.23\textwidth} p{0.23\textwidth} p{0.32\textwidth}}
\toprule
\textbf{Failure scope} & \textbf{What can go wrong} & \textbf{Verification routine} & \textbf{Caught example} \\
\midrule
\textbf{E1.}\\Chart / table row-column mismatch
& A required fact reads a value from a regulatory table but tracks the wrong row or column for the scenario (wrong load case, wrong ship-type notation, wrong material grade).
& Re-derive table coordinates from the scenario parameters; compare the value at the correct \emph{(row, column)} with the value claimed in the fact.
& \texttt{R500\_0036} (Pt3.Ch4.Sec2, T0): fact reads $C_{YR}{=}{-}1$ from Table~11 for the BSR-1P fatigue load case; the source has $C_{YR}{=}1$ for BSR-1P --- the $-1$ value belongs to the separate $C_{YG}$ row (gravity component), not $C_{YR}$. \\
\midrule
\textbf{E2.}\\Formula integrity
& A required fact asserts a derivation that violates the rule's formula structure: wrong operand, wrong coefficient source, wrong rule branch substituted into a formula slot.
& Symbolically reconstruct the derivation from the source formula; compare operands and coefficient inputs against the fact's expression.
& \texttt{F500\_0040} (Pt3.Ch8.Sec1, T2): for a PMA enlarged stiffener treated as a primary supporting member, the fact uses the stiffener web rule $t_w \ge h_w/75 \cdot \sqrt{R_{eH}/235}$; the source's PSM web rule is $t_w \ge s_w/C_w \cdot \sqrt{R_{eH}/235}$ with $C_w{=}100$ (or $125$ for double skin), not the stiffener coefficient. \\
\midrule
\textbf{E3.}\\Default-vs-special branch error
& A required fact applies the wrong branch of a default / special-case case tree, where the scenario unambiguously selects the other branch and the branches yield materially different answers.
& Walk the rule's case tree; check that the scenario unambiguously selects the cited branch. If the scenario leaves the branch choice ambiguous, note the authoring ambiguity rather than treating it as a fact defect.
& \texttt{F500\_0137} (Pt5.Ch2.Sec8, T4): for a container ship, the fact applies the generic harbour-bending factor $f_{har}{=}0.5$ from Pt3.Ch5.Sec2; the source explicitly says ``unless otherwise defined in Pt.5,'' and Pt5.Ch2.Sec3~[2.3.1] defines $f_{har\text{-}M}{=}0.9$ for container ships --- the special branch reverses the compliance result. \\
\bottomrule
\end{tabular}
\caption{The three failure-mode guardrails of the v5d audit rule-set (\S\ref{sec:v5d}). Each scope is anchored to a structural primitive of regulatory source text. The same three rules apply unchanged to 12 CFR Part~217 because the same primitives appear in the Basel corpus: regulatory tables (e.g., risk-weight grids), regulatory formulas (e.g., capital ratios), and regulatory case structures (e.g., method-1 / method-2 alternatives).}
\label{tab:v5d-scopes-app}
\end{table}
\FloatBarrier

\paragraph{Worked example: conditional rules.} Regulatory clauses are often piecewise (``if \dots, otherwise if \dots''). Graph nodes are sections, not branches, so a piecewise clause needs no special handling in the graph: each item's scenario pins the parameters that select one branch, and selecting that branch is itself a required fact. DNV Pt3.Ch12.Sec10 [2.1.1]--[2.1.2] sets the minimum freeing-port area for a bulwark well with four conditions: $A = 0.7 + 0.035\,\ell_b$ for $\ell_b \le 20$\,m and $A = 0.07\,\ell_b$ for $\ell_b > 20$\,m; an increase of 0.004\,m$^2$ per metre of well per 0.1\,m of average bulwark height above 1.2\,m (and a permitted decrease below 0.9\,m); a 50\% increase for ships with no sheer (linear interpolation for sheer below standard); and half the area for wells on superstructure decks. Released item \texttt{R500\_0006} (T0) describes a freeboard-deck well 28\,m long with a 1.5\,m bulwark and standard sheer. Its required facts are: the $\ell_b > 20$\,m branch applies, giving 1.96\,m$^2$; the height branch is triggered (1.5\,m $>$ 1.2\,m); the excess is three 0.1\,m increments of $0.004 \times 28 = 0.112$\,m$^2$, a correction of 0.336\,m$^2$; and the minimum area is 2.296\,m$^2$ per side. The sibling item \texttt{R500\_0117} (24\,m, 1.5\,m, no sheer) exercises the no-sheer branch as well, ending at $1.968 \times 1.5 = 2.952$\,m$^2$. A model that follows the chain correctly but applies the $\ell_b \le 20$\,m formula, or omits the no-sheer increase, fails the item; E3 targets exactly this default-versus-special-branch error.

\section{Source-ingestion pipeline}
\label{app:ingestion}

Source ingestion has two corpus-specific paths. For DNV Ship Rules, we use MinerU~\citep{minerU} to extract structured markdown from regulatory PDFs. For 12 CFR Part~217, we use markdown prepared from the public eCFR text and bypass PDF extraction. The source text fed to evaluated systems and to the v5d audit is markdown in both cases; chart and figure fidelity is therefore bounded by MinerU's rendering only for DNV PDF-derived items, which is a known limitation for DNV items whose \textit{required\_facts} reference design-load or dimensional charts. Per-corpus configuration consists of (i)~a section-identifier regex and (ii)~an anchor-expansion rule for \texttt{full\_context} assembly; generation, audit, and judge prompts transfer without per-corpus rewriting.

\section{Sample item}
\label{app:sampleitem}

We render one released DNV item end-to-end so a reader who never opens the artefact sees what an item looks like. Item \texttt{F500\_0029} (DNV Ship Rules, Pt3.Ch4.Sec7, T2) asks for the design pressure on a web frame inside a ballast tank of a 180\,m bulk carrier.

\paragraph{Scenario (verbatim).}
\textit{``A naval architect is designing a 180-metre bulk carrier with a double-bottom ballast tank. The tank has an internal web frame (primary supporting member) spanning between the inner bottom and the tank top. The designer needs to determine the design internal pressure to apply to this web frame for the structural strength assessment. The tank geometry is straightforward --- no pressure relief valves are fitted, and the tank is used exclusively for seawater ballast. What pressure value, in kN/m\textsuperscript{2}, must be used for the web frame of this primary supporting member when checking its strength under the applicable design load scenario for normal seagoing operations?''}

\paragraph{Cross-reference chain.}
\texttt{Pt3.Ch4.Sec7 $\to$ Sec6 [3.1]} (depth 1, T2: cross-section within the same chapter Pt3.Ch4). Sec7 Table~1 assigns internal structures in tanks the load component $P_{int}$, defined in the Sec7 symbols as the ``minimum pressure for internal structures in tanks as given in Sec.6 [3.1]''; Sec6 [3.1] sets $P_{int} = 12$\,kN/m\textsuperscript{2}. The hop was labelled necessary in the expert hop audit (Appendix~\ref{app:construct-hops}).

\paragraph{Required atomic facts (gold derivation).}
\begin{enumerate}\itemsep0pt
\item The applicable load component for internal structures in tanks (e.g.\ web of primary supporting members) is $P_{int}$.
\item $P_{int}$ is defined in the internal loads section, not derived from the tank static or dynamic pressure formulas.
\item $P_{int} = 12$\,kN/m\textsuperscript{2}.
\item This fixed value of 12\,kN/m\textsuperscript{2} applies regardless of tank geometry, filling level, or liquid density.
\item The 12\,kN/m\textsuperscript{2} pressure is used for the web of primary supporting members inside the tank, not for the tank boundary plating.
\end{enumerate}

\paragraph{Expected verdict.}
The web frame is designed for $P_{int} = $ \textbf{12\,kN/m\textsuperscript{2}} (Pt3.Ch4.Sec6 [3.1]), independent of tank geometry, filling level and liquid density; the value applies to the web of the primary supporting member, not to the tank boundary plating.

\paragraph{Strict scoring.} A model answer is correct only if a Sonnet 4.6 judge verifies all five required facts present in the answer text. An answer that states 12\,kN/m\textsuperscript{2} but omits e.g.\ fact 1 (that the load component is $P_{int}$ from the Sec7 design-load table) is graded \emph{incorrect}, since RegBench grades source-grounded derivation, not conclusion-only accuracy. The full JSON record for this item (including \texttt{annotator\_grounding} with the start-clause / end-clause / chain-summary / expected-derivation fields) is the corresponding line of \texttt{data/dnv.jsonl} in the released artefact, keyed by \texttt{id == "F500\_0029"}; Appendix~\ref{app:tuplematch} maps each JSON field onto the formal tuple from \S\ref{sec:taskformulation}.

\section{Tuple-field mapping for a released item}
\label{app:tuplematch}

This appendix maps the released JSON record onto the formal tuple from \S\ref{sec:taskformulation}:
\[
(\textit{scenario}, \textit{anchor}, \textit{chain}, \textit{required\_facts}, \textit{verdict}).
\]
We render the mapping for two items: a DNV Ship Rules example (\texttt{F500\_0029}, the worked item from Appendix~\ref{app:sampleitem}) and a 12 CFR Part~217 example (\texttt{B\_T2\_0011}). The same JSON schema applies in both corpora, so the mapping ports unchanged.

\paragraph{Common dataset metadata (all items).}
\texttt{id}, \texttt{domain} (\texttt{dnv\_ru\_ship} or \texttt{basel\_12cfr217}), \texttt{tier} (0--4), \texttt{format} (\texttt{explanation} or \texttt{multiple\_choice}), and \texttt{tested\_pattern} (e.g.\ \texttt{multi\_hop\_navigation}, \texttt{cross\_section\_lookup}). These fields support stratification and analysis but are not part of the formal tuple.

\paragraph{Example 1 --- DNV \texttt{F500\_0029} (T2, Pt3.Ch4.Sec7).}
\begin{table}[h]
\caption{Tuple-field mapping for the DNV worked item \texttt{F500\_0029} (Pt3.Ch4.Sec7, T2): formal tuple components in \S\ref{sec:taskformulation} mapped to the released JSON schema fields, with the released value excerpted for each field.}
\label{tab:tuplematch-dnv}
\centering
\footnotesize
\setlength{\tabcolsep}{4pt}
\renewcommand{\arraystretch}{1.15}
\begin{tabular}{@{}p{0.20\linewidth} p{0.30\linewidth} p{0.42\linewidth}@{}}
\toprule
Tuple field & JSON path & Released value (excerpt) \\
\midrule
\textit{scenario}        & \texttt{question\_text} (+ \texttt{scenario\_parameters}) & ``A naval architect is designing a 180-metre bulk carrier with a double-bottom ballast tank \dots~What pressure value, in kN/m\textsuperscript{2}, must be used for the web frame \dots'' (full text in Appendix~\ref{app:sampleitem}) \\
\textit{anchor}          & \texttt{source\_section}                                  & \texttt{Pt3.Ch4.Sec7} \\
\textit{chain}           & \texttt{chain.\{start, end, path, depth, edges\_raw\}}    & \texttt{Pt3.Ch4.Sec7 $\to$ Sec6 [3.1]}; depth 1; cross-section within same chapter \\
\textit{required\_facts} & \texttt{required\_facts} (ordered list of 5)              & 5 atomic facts: load component $P_{int}$; source of $P_{int}$ (internal-loads section, not the tank pressure formulas); value 12 kN/m\textsuperscript{2}; independence from geometry, filling and density; applies to the web, not the boundary plating (verbatim list in Appendix~\ref{app:sampleitem}) \\
\textit{verdict}         & implied by \texttt{required\_facts}                       & $P_{int} = 12$ kN/m\textsuperscript{2} for the web of the primary supporting member (Pt3.Ch4.Sec6 [3.1]) \\
\midrule
(derivation)             & \texttt{annotator\_grounding.}\allowbreak\texttt{\{start\_clause, end\_clause, chain\_summary, expected\_derivation\}} & SME-anchored clause spans + verbatim derivation chain (used for audit re-review, not for model input) \\
(quality filters)        & \texttt{leak\_check}                                       & confidence-gate result released as a JSON object on each item; per-item v5d audit verdicts are released alongside the pool; contested SME re-review labels are released and agreeing ones retained internally (\S\ref{sec:release}) \\
\bottomrule
\end{tabular}
\end{table}

\paragraph{Example 2 --- Basel \texttt{B\_T2\_0011} (T2, Pt217.SubpartD.Sec217.32).}
A Basel-side T2 item on the risk-weighted asset amount of a cleared derivative transaction through a qualifying central counterparty. The same JSON schema applies (Table~\ref{tab:tuplematch-basel}); the only corpus-specific difference is in \texttt{chain.kinds}, which uses \texttt{same\_subpart} / \texttt{cross\_subpart} edges instead of DNV's \texttt{within\_chapter} / \texttt{cross\_chapter} (the schema-slot binding is documented in Appendix~\ref{app:tier-mapping}).

\begin{table}[h]
\caption{Tuple-field mapping for the Basel worked item \texttt{B\_T2\_0011} (Pt217.SubpartD.Sec217.32, T2). Same JSON schema as Table~\ref{tab:tuplematch-dnv}; corpus-specific differences are confined to \texttt{chain.kinds} edge labels (\texttt{same\_subpart} / \texttt{cross\_subpart}).}
\label{tab:tuplematch-basel}
\centering
\footnotesize
\setlength{\tabcolsep}{4pt}
\renewcommand{\arraystretch}{1.15}
\begin{tabular}{@{}p{0.20\linewidth} p{0.30\linewidth} p{0.42\linewidth}@{}}
\toprule
Tuple field & JSON path & Released value (excerpt) \\
\midrule
\textit{scenario}        & \texttt{question\_text}                              & ``A Board-regulated institution acts as a clearing member client and executes a portfolio of interest rate swap contracts through a central counterparty (CCP) \dots~initial margin of \$50 million \dots~exposure amount \dots~is \$120 million \dots'' \\
\textit{anchor}          & \texttt{source\_section}                              & \texttt{Pt217.SubpartD.Sec217.32} \\
\textit{chain}           & \texttt{chain.\{start, end, path, depth, kinds, raws\}} & \texttt{Sec217.32 $\to$ Sec217.35}; depth 1; \texttt{kinds = [same\_subpart]}; \texttt{raws = [\S 217.35(b)(3)(i)]} \\
\textit{required\_facts} & \texttt{required\_facts} (ordered list of 5)         & 5 atomic facts: trade exposure amount (\$120M + \$50M = \$170M); QCCP branch of the clearing-member-client rules; 2\% risk weight unavailable (no joint-default protection); 4\% fallback risk weight; risk-weighted asset amount \$170M $\times$ 4\% = \$6.8M \\
\textit{verdict}         & implied by \texttt{required\_facts}                  & Trade exposure \$170M; risk weight 4\%; risk-weighted asset amount \$6.8M \\
\midrule
(derivation)             & \texttt{annotator\_grounding.*}                       & SME-anchored clause spans across SubpartD \\
(quality filters)        & \texttt{leak\_check}                                  & confidence-gate result released as a JSON object on each item; per-item v5d audit verdicts and the reviewer-B/C/D disposition ledger are released; agreeing SME labels are retained internally (\S\ref{sec:release}) \\
\bottomrule
\end{tabular}
\end{table}

\paragraph{Schema portability.}
The two examples differ only in (i) the \texttt{domain} value, (ii) corpus-specific \texttt{chain.kinds} labels (DNV uses chapter/part edges; Basel uses subpart edges), and (iii) the per-corpus structural unit that fills the schema's \emph{chapter} slot (DNV Chapter vs Basel Subpart, cf.\ Appendix~\ref{app:tier-mapping}). The tuple fields themselves --- \textit{scenario}, \textit{anchor}, \textit{chain}, \textit{required\_facts}, \textit{verdict} --- are corpus-independent and resolve to the same JSON paths in both items, which is what lets the construction pipeline and the v5d audit transfer unchanged across DNV and Basel.

\section{Prompt templates}
\label{app:prompts}

The locked v5d audit prompt is released verbatim at \texttt{prompts/v5d\_audit.md} in the GitHub release. The generation, scenario-synthesis, confidence re-score, and answer-grading judge prompts are reproduced inline in the released pipeline source (\texttt{pipeline/generation/} and \texttt{pipeline/judge/}); a stand-alone reference implementation of the strict atomic-fact-conjunction grader ships at \texttt{examples/grade\_strict.py}.

\paragraph{Answer prompts.} Every leaderboard answer comes from a single user message built from one of the templates below; we set no system prompt. \texttt{<CONTEXT>} is the source text given to the model (the practitioner-scope sections for \texttt{full\_context}, the BM25 top-10 sections for \texttt{bm25+reader}), each section headed by its identifier, and \texttt{<QUESTION>} is the item's question text. The DNV and Basel templates differ only in domain wording and citation format. GPT-5.4, GPT-5.6-sol and GPT-5.6-terra are run through the Codex CLI, which adds its own agent instructions; for these runs the corpus-specific preamble shown last is placed before the template, and the CLI runs read-only in an empty directory.

\noindent\textit{DNV, \texttt{full\_context}} (all \texttt{full\_context} arms):
\begin{lstlisting}
You are a ship-design verification assistant. Below are excerpts from the DNV ship classification rules. Read them, then answer the question using the applicable clauses.

## SOURCE DOCUMENTS

<CONTEXT>

## QUESTION

<QUESTION>

## INSTRUCTIONS
Find the relevant clauses in the source documents and reason through them step by step. Cite the clause numbers you use (e.g., "Pt.3 Ch.6 Sec.7 [1.1.2]"). Answer with concrete numeric results where the question asks for them.
\end{lstlisting}

\noindent\textit{Basel, \texttt{full\_context}} (all \texttt{full\_context} arms):
\begin{lstlisting}
You are a bank capital-adequacy compliance assistant. Below are excerpts from 12 CFR Part 217, the Federal Reserve Board's capital-adequacy regulation for Board-regulated institutions. Read them, then answer the question using the applicable paragraphs.

## SOURCE DOCUMENTS

<CONTEXT>

## QUESTION

<QUESTION>

## INSTRUCTIONS
Find the relevant paragraphs in the source documents and reason through them step by step. Cite the specific § and paragraph (e.g., "§ 217.22(d)(3)(ii)"). Answer with concrete numeric results where the question asks for them.
\end{lstlisting}

\noindent\textit{DNV, \texttt{bm25+reader}} (Sonnet 4.6):
\begin{lstlisting}
You are a ship-design verification assistant. Below are excerpts from the DNV ship classification rules retrieved by a search system. Read them, then answer the question.

## RETRIEVED DOCUMENTS

<CONTEXT>

## QUESTION

<QUESTION>

## INSTRUCTIONS
Find the relevant clauses in the retrieved documents and reason through them step by step. Cite the clause numbers you use. Answer with concrete numeric results where asked.
\end{lstlisting}

\noindent\textit{Basel, \texttt{bm25+reader}} (Sonnet 4.6):
\begin{lstlisting}
You are a bank capital-adequacy compliance assistant. Below are excerpts from 12 CFR Part 217 retrieved by a search system. Read them, then answer the question.

## RETRIEVED DOCUMENTS

<CONTEXT>

## QUESTION

<QUESTION>

## INSTRUCTIONS
Find the relevant paragraphs in the retrieved documents and reason through them step by step. Cite the specific § and paragraph (e.g., "§ 217.22(d)(3)(ii)"). Answer with concrete numeric results where the question asks for them.
\end{lstlisting}

\noindent\textit{Codex CLI preamble, DNV} (GPT-5.4, GPT-5.6-sol, GPT-5.6-terra):
\begin{lstlisting}
STRICT RULES FOR THIS TASK (violating these invalidates your response):
1. DO NOT run any shell commands, read any files, or use any tools.
2. DO NOT access <benchmark data directories> (paths redacted), or any
   file containing 'pilot_', 'regbench', 'annotations', 'required_facts',
   'annotator_grounding', or 'expected_derivation'.
3. DO NOT search the web, use grep, cat, find, ls, or any filesystem operation.
4. Answer ONLY from the SOURCE DOCUMENTS provided below and your own reasoning.
5. Treat this as a closed evaluation: the only inputs are the prompt text below.

Any response that relies on information outside the prompt below will be
rejected as a benchmark leak.

---
\end{lstlisting}

\noindent\textit{Codex CLI preamble, Basel} (GPT-5.4, GPT-5.6-sol, GPT-5.6-terra):
\begin{lstlisting}
STRICT RULES FOR THIS TASK (violating these invalidates your response):
1. DO NOT run any shell commands, read any files, or use any tools.
2. DO NOT access <benchmark data directories> (paths redacted), or any
   file containing 'basel_', 'regbench', 'annotations', 'required_facts',
   'annotator_grounding', or 'expected_derivation'.
3. DO NOT search the web, use grep, cat, find, ls, or any filesystem operation.
4. Answer ONLY from the SOURCE DOCUMENTS provided below and your own reasoning.
5. Treat this as a closed evaluation: the only inputs are the prompt text below.

Any response that relies on information outside the prompt below will be
rejected as a benchmark leak.

---
\end{lstlisting}

\section{Reproducibility manifest}
\label{app:reproducibility}

\paragraph{Leaderboard with intervals.} Table~\ref{tab:leaderboard-ci} gives the counts and Wilson 95\% intervals behind Table~\ref{tab:leaderboard}. Judge replies that could not be parsed after re-querying are scored incorrect, as for every system (0--4 per system and corpus).

\begin{table}[h]
\caption{Strict accuracy counts and Wilson 95\% intervals (\%) behind Table~\ref{tab:leaderboard}.}
\label{tab:leaderboard-ci}
\centering
\scriptsize
\setlength{\tabcolsep}{3pt}
\begin{tabular}{l cc cc}
\toprule
& \multicolumn{2}{c}{\textbf{DNV} ($N=499$)} & \multicolumn{2}{c}{\textbf{Basel} ($N=281$)} \\
\cmidrule(lr){2-3}\cmidrule(lr){4-5}
Model & Primary & Cross-judge & Primary & Cross-judge \\
\midrule
GPT-5.6-sol \texttt{fc} & 246 [44.9--53.7] & 218 [39.4--48.1] & 158 [50.4--61.9] & 148 [46.8--58.4] \\
BM25+Sonnet 4.6 & 222 [40.2--48.9] & 204 [36.7--45.2] & 160 [51.1--62.6] & 140 [44.0--55.6] \\
Sonnet 4.6 \texttt{fc} & 220 [39.8--48.5] & 207 [37.2--45.9] & 146 [46.1--57.7] & 132 [41.2--52.8] \\
GPT-5.4 \texttt{fc} & 215 [38.8--47.5] & 199 [35.7--44.2] & 127 [39.5--51.0] & 106 [32.3--43.5] \\
GPT-5.6-terra \texttt{fc} & 202 [36.3--44.8] & 183 [32.6--41.0] & 139 [43.7--55.3] & 122 [37.7--49.3] \\
Qwen3.6-Plus \texttt{fc} & 179 [31.8--40.2] & 163 [28.7--36.9] & 100 [30.2--41.3] & 81 [23.8--34.4] \\
MiniMax-M2.7 \texttt{fc} & 83 [13.6--20.2] & 75 [12.2--18.4] & 48 [13.1--21.9] & 47 [12.8--21.5] \\
\bottomrule
\end{tabular}
\end{table}

The released artefact contains: (i)~the 827-question / 4{,}766-fact promoted pool; (ii)~the v5d audit prompt verbatim (\texttt{prompts/v5d\_audit.md}); (iii)~per-item v5d audit dispositions on the audited subset of the released pool (\texttt{data/v5d\_verdicts.jsonl}; full pilot coverage and the DNV calibration audit slice; per-fact reads regenerable by re-running the audit driver with the locked prompt --- see \texttt{data/v5d\_verdicts.README.md}); (iv)~the answer-grading judge prompt and the strict-conjunction grader as a stand-alone reference implementation (\texttt{examples/grade\_strict.py}); (v)~the construction, audit, and evaluation pipeline source code (cross-reference graph extraction, scenario synthesis, v5d audit driver, baseline runners, judge); (vi)~the DNV PDF$\to$markdown ingestion driver with a vendored MinerU build; (vii)~per-tier sample items rendered in Appendix~\ref{app:sampleitem} and Appendix~\ref{app:tuplematch}; (viii)~a reproducibility manifest with file checksums and model-version metadata (\texttt{MANIFEST.json}); (ix)~MLCommons Croissant~\citep{akhtar2024croissant} v1.1 metadata at \texttt{artifacts/croissant.json}. The artefact also contains: (x)~SME-vs-v5d and SME-vs-judge disagreement logs, with per-item SME labels and reviewer rationale on every contested label (\texttt{artifacts/sme\_stats/disagreements/}); (xi)~the flag-to-disposition ledger (repair / kill / spurious) and the 837$\to$827 kill ledger (\texttt{artifacts/sme\_stats/disposition\_ledger.json}); (xii)~per-fact primary- and cross-judge verdicts for every evaluated system, with full answer text for the GPT-5.6 runs; (xiii)~the SME-certified perturbed answer keys of Appendix~\ref{app:independence} with their re-judged verdicts. Agreeing SME labels and the answer text of the five frozen systems are retained internally to preserve audit-slate integrity (\S\ref{sec:release}); DNV source PDFs are not redistributed but are available after free DNV registration (Appendix~\ref{app:datasheet}).
The benchmark release page is hosted at \url{https://regbench.github.io/}.

\paragraph{Reasoning effort and decoding.} Reasoning effort is held fixed at \texttt{medium} for every run that sets it, with two exceptions: the v5d audit pipeline (Appendix~\ref{app:v5d-derivation}) runs GPT-5.4 at \texttt{xhigh}, and GPT-5.6-terra is evaluated at \texttt{high}. GPT-5.6-sol, the GPT-5.4 judge replay (Appendix~\ref{app:crossjudge}), and the cross-vendor v5d replay (Appendix~\ref{app:auditcalibration}) use \texttt{medium}. The GPT-5.4 leaderboard runs send no effort setting and so run at the model's default (\texttt{high}). The Sonnet 4.6 (including the BM25 reader), Qwen3.6-Plus and MiniMax-M2.7 answer runs and the Sonnet 4.6 primary judge send no effort setting either; answers use the decoding in \S\ref{sec:setup}, and the primary judge sends $\textit{temperature}=0$, $\textit{max\_tokens}=16{,}384$; the DeepSeek-v4-pro cross-judge runs at the vendor's default reasoning setting, since reasoning tokens share its output budget, and replies that exhaust the budget before emitting a verdict are re-queried with a larger one. We do not boost effort beyond these settings: the leaderboard reports each model at the compute regime an end-user would reasonably pay for, not at saturation.

\section{Datasheet}
\label{app:datasheet}

We follow the Datasheets-for-Datasets format~\citep{gebru2021datasheets}.

\paragraph{Motivation.} Created to enable evaluation of LLMs on source-grounded multi-hop regulatory reasoning, a capability not isolated by existing benchmarks (\S\ref{sec:related}). Created by the RegBench authors; the work received no external funding.

\paragraph{Composition.} 827 instances (questions); each instance is a tuple of \texttt{(scenario, anchor, chain, required\_facts, verdict)} (\S\ref{sec:taskformulation}). 546 from DNV Ship Rules (R500\_, F500\_, P50\_ prefixes), 281 from 12 CFR Part~217 (B\_ prefix). 4{,}766 atomic-fact propositions across all questions. No missing instances or hidden splits beyond the public release. No personal or sensitive content (scenarios involve hypothetical ship designs and bank capital positions).

\paragraph{Collection.} Scenarios are LLM-synthesised (Sonnet 4.6 at $T{=}0.3$) over chains sampled from the cross-reference graphs of two public regulatory corpora (DNV Ship Rules; 12 CFR Part 217). DNV source PDFs are obtained from \url{https://standards.dnv.com/explorer/RU-SHIP} and parsed with MinerU~\citep{minerU}; 12 CFR Part~217 uses markdown prepared from the public eCFR text. Section identifiers are normalised in both corpora. Every released item either passed v5d or was repaired after SME re-review of its v5d flag; items with non-repairable defects (10 total) were killed during SME re-review and are not in the release. The pipeline timeline is 2026-Q1 to 2026-Q2.

\paragraph{Pre-processing / cleaning / labelling.} The markdown source used for each corpus is preserved alongside the released items so source-ingestion and DNV chart-fidelity issues (\S\ref{app:ingestion}) are reproducible. The annotation protocol is documented in Appendix~\ref{app:auditcalibration}: blinded, source-backed re-solve with first-faulty-step localisation; SMEs see v5d's item-level disposition as an advisory hint on flagged items but never see v5d's per-fact reasoning on v5d-passed items (interface contract that supports the structurally-blind 0/446 miss rate measurement). Agreeing SME annotation labels and the annotation interface are retained internally, to preserve audit-slate integrity for future benchmark versioning; contested labels, disagreement logs and the disposition ledger are released (Appendix~\ref{app:reproducibility}).

\paragraph{Uses.} Intended for evaluation of LLMs and retrieval systems on source-grounded multi-hop regulatory reasoning, analysis of degradation with required regulatory context scope, and auditing benchmark-construction pipelines for regulatory corpora. Not intended for: training compliance-decision systems; certifying any model for production regulatory use.

\paragraph{Distribution.} The benchmark release page is \url{https://regbench.github.io/}. The GitHub repository distributes the benchmark under \textbf{CC BY-NC 4.0}. This paper uses release \texttt{v1.0.1}. Source-corpus PDFs are NOT redistributed: the DNV PDFs are gated behind a free DNV registration, and section identifiers in the released items map deterministically to those PDFs so downstream users can re-fetch and re-extract the markdown the pipeline operates on; 12 CFR Part~217 markdown is prepared from the public eCFR text. The released GitHub repository ships a vendored MinerU build and a section-level extraction driver so the DNV markdown is reproducible from a registered user's downloaded PDFs without further configuration.

\paragraph{Audit disagreement ledger.} The release repository includes the aggregated SME disagreement ledger (\texttt{artifacts/sme\_stats/disagreements/}): one file for judge--SME disagreements in answer grading and one each for v5d--reviewer disagreements in the DNV and Basel item audits. Each record gives the contested label, its direction, the visibility condition under which it was made, and reviewer notes where available; companion files report per-slice agreement with Wilson 95\% intervals and the complete flag-to-disposition ledger.

\paragraph{Maintenance.} Maintained by the authors for at least 24 months post-publication. Contact via the release repository. Errata batched quarterly. Canary items embedded in the candidate pool support post-release leakage monitoring. On detection of leakage above a published threshold, a saturation refresh is triggered. The release repository is hosted at \url{https://github.com/regbench/regbench}.

\section{Croissant metadata, license, and hosting}
\label{app:croissant}

The release ships an MLCommons Croissant~v1.1 metadata descriptor at \texttt{artifacts/croissant.json}, validated against the official MLCommons Croissant validator. Both the core fields (\texttt{name}, \texttt{description}, \texttt{license}, \texttt{version}, \texttt{distribution}, per-pool record-set schemas with field-level types) and the Responsible-AI (RAI) extension fields are populated: \texttt{rai:dataCollection} (LLM-synthesised over public regulatory cross-reference graphs), \texttt{rai:dataAnnotationProtocol} (two-stage v5d audit + SME source-grounded re-review; protocol detail in \S\ref{sec:audit}), \texttt{rai:dataAnnotationAnalysis} (the calibration numbers reported in this paper), \texttt{rai:dataLimitations} (mirrors Appendix~\ref{app:limitations}), \texttt{rai:dataSocialImpact} (intended for evaluation; not for training compliance-decision systems), \texttt{rai:dataBiases} (English-only; two-corpus coverage; English-language regulatory regimes), \texttt{rai:personalSensitiveInformation} (none).

\section{How the v5d locked rules were derived}
\label{app:v5d-derivation}

This appendix documents how the locked v5d audit prompt (\S\ref{sec:v5d}, Appendix~\ref{app:v5d-scopes}) was constructed. The construction was an SME-driven prompt-tuning loop on a closed development pool, frozen before any downstream split was touched. We describe the loop, the development pool, the version progression, the knob-by-knob ablation, and the freeze criterion. The locked prompt and audit driver are released; per-version numbers are reported in Table~\ref{tab:v5d-ablation-app}.

\paragraph{Method (one-paragraph summary).} SMEs source-grounded re-reviewed every item in a held-out development pool and flagged each defective \texttt{required\_fact} together with a short free-text reason summary (e.g., on \texttt{R500\_0036}: ``Table~11 row swap --- fact reads $C_{YR}{=}{-}1$ for BSR-1P, but the source has $C_{YR}{=}1$ for BSR-1P; the $-1$ value belongs to the separate $C_{YG}$ row''). We grouped reason summaries by the structural primitive of regulatory source they touched --- table cells, formula expressions, and case-tree branches --- and distilled three recurring failure scopes (E1/E2/E3 in the paper, T1/T2/T3 in the prompt) that together accounted for the substantive defects in the pool. Each scope was promoted to an explicit pattern guardrail in the audit prompt: a verdict of \texttt{incorrect} on that scope is admissible only when ALL of the scope's pattern triggers fire precisely (Appendix~\ref{app:v5d-scopes}). Prompt versions were measured against the SME labels and ranked on the source-backed SME-3 subset by recall $+$ precision$/5$, subject to recall $\ge 80\%$ and a 15--25\% flag rate. The v5d locked configuration is the assembly that survived this loop. After lock, no clause of the prompt was altered for any downstream application.

\paragraph{Development pool.} The dev pool is 148 DNV questions: 48 items from the SME-1 design pilot plus the 100 TRAIN items from a subsequent SME-3 source-backed audit, with 16 SME-flagged positives and 132 SME-passed negatives. Every dev item carries (a) a per-fact label set, (b) an item-level verdict, and (c) for flagged facts, an SME free-text reason summary citing the offending source primitive. The pool is disjoint from DNV TEST, the DNV selective audit split and 12 CFR Part~217. Its items are drawn from the DNV pilot and scale pools and therefore overlap the evaluation pools of \S\ref{sec:experiments}; prompt development used only their SME audit labels, never model answers or leaderboard results.

\paragraph{Version progression.} Five generations of the prompt were tried before lock.

\begin{itemize}
\item \textbf{v1 (baseline neutral).} Flag any \texttt{required\_fact} not directly verifiable in source. Recall 100\%, item agreement 38\%, flag rate $\sim$73\% --- catches everything but over-flags paraphrase nuance.
\item \textbf{v2 (conservative).} Flag only on explicit verbatim contradictions. Recall fell to 62\%; agreement rose to 80\%. Trades too much recall for the precision gain.
\item \textbf{v3 (chain-of-verdicts with mandatory source-span citation, broader source loading, \texttt{multi\_uncertain} aggregation).} With \texttt{multi\_uncertain} aggregation, recall returned to 100\% on the 16-positive set at 76\% agreement (81.2\% recall and 79.1\% agreement with its native item verdict, the setting in Table~\ref{tab:v5d-ablation-app}). v3 was used as the held-line baseline for v5 development.
\item \textbf{v5 family (modular knobs).} Decomposed the v3 line into five knobs --- (1) tightened \texttt{incorrect} verdict (substantive contradictions only), (2) clause-numbering / sub-bracket convention, (3) JSON output schema, (4) strong conservative-bias replacement, (5) E1/E2/E3 pattern guardrails distilled from the SME reason summaries --- and ablated their combinations as v5a/b/c/d (Table~\ref{tab:v5d-ablation-app}).
\end{itemize}

\paragraph{Knob-by-knob ablation on the dev pool.} v5d combines all knobs and was the configuration locked for downstream use. Table~\ref{tab:v5d-ablation-app} reports each variant on the full dev pool and on the SME-3 subset used for selection.

\begin{table}[h]
\centering
\small
\setlength{\tabcolsep}{6pt}
\renewcommand{\arraystretch}{1.15}
\resizebox{\linewidth}{!}{%
\begin{tabular}{l p{0.30\textwidth} cccc cccc}
\toprule
& & \multicolumn{4}{c}{Full dev pool ($n=148$)} & \multicolumn{4}{c}{SME-3 subset ($n=100$)} \\
\cmidrule(lr){3-6}\cmidrule(lr){7-10}
\textbf{Tag} & \textbf{Composition} & \textbf{Flags} & \textbf{Rec.} & \textbf{Prec.} & \textbf{Agree} & \textbf{Rec.} & \textbf{Prec.} & \textbf{Agree} & \textbf{Flag rate} \\
\midrule
v1 & Aggressive base, narrow source & 108 & 100 & 14.8 & 37.8 & -- & -- & -- & -- \\
v2 & Conservative base, narrow source & 34 & 62.5 & 29.4 & 79.7 & -- & -- & -- & -- \\
v3 & Chain-of-verdicts, broad source (native item-verdict) & 41 & 81.2 & 31.7 & 79.1 & -- & -- & -- & -- \\
\midrule
v5a & Tightened-\texttt{incorrect} base (knobs 1--3) & 24 & 75.0 & 50.0 & 89.2 & 75.0 & 56.2 & 90.0 & 16 \\
v5b & v5a + conservative-bias replacement (knob 4) & 25 & 81.2 & 52.0 & 89.9 & 83.3 & 55.6 & 90.0 & 18 \\
v5c & v5a + E1/E2/E3 pattern guardrails (knob 5) & 22 & 75.0 & 54.5 & 90.5 & 75.0 & 60.0 & 91.0 & 15 \\
\textbf{v5d} & \textbf{All knobs (1--5)} & \textbf{26} & \textbf{81.2} & \textbf{50.0} & \textbf{89.2} & \textbf{83.3} & \textbf{58.8} & \textbf{91.0} & \textbf{17} \\
\bottomrule
\end{tabular}
}
\caption{Prompt-version ablation (\%) on the 148-question DNV dev pool (48 SME-1 pilot $+$ 100 SME-3 source-backed audit; 16 dev-time SME-flagged positives) and on its SME-3 subset (12 positives), using each version's native item-level verdict. Versions were selected on the SME-3 subset by recall $+$ precision$/5$ subject to recall $\ge 80\%$ and a 15--25\% flag rate, where v5d scores 0.951 and v5b 0.944; v1--v3 precede the v5 selection and were not scored on the subset. On the full pool v5b and v5d are effectively tied: they catch the same 13 positives and v5d raises one more false flag. v5a/b/c are intermediate ablations not used downstream. The table uses dev-time pre-rejudge labels for comparability across versions; after the post-rejudge SME-3 re-review, v5d reaches 17/17 precision and 17/18 = 94\% recall on substantive defects. The main-text calibration (Table~\ref{tab:calibration}) is computed on the 200-item TRAIN$+$TEST pool.}
\label{tab:v5d-ablation-app}
\end{table}

\paragraph{From SME reason summaries to pattern guardrails.} The three pattern guardrails in v5d (T1 table row/column mismatch, T2 formula integrity, T3 default-vs-special branch; verbatim text in Appendix~\ref{app:v5d-scopes}) are not authored from first principles --- they are the structural distillation of the SME free-text reason summaries on the dev pool. Each guardrail records the conjunctive trigger conditions a defect on that scope had to satisfy in the SME write-ups: e.g.\ T1's three-part trigger (table present in source, scenario-matching row+column locatable, source-cell value materially different from fact's claim) is the minimal ALL-of-the-following the SMEs themselves required before they would call a table-cell mismatch a real defect rather than a paraphrase concern. Promoting these conditions into the prompt as ALL-must-hold checks is what lifts agreement against pre-rejudge dev labels from $\sim$79\% (v3 native) to $\sim$89\% (v5d) at unchanged recall (81.2\%); after the post-rejudge SME-3 re-review, v5d's recall on substantive defects is 17/18 = 94\%.

\paragraph{Freeze criterion and lock point.} v5d was locked when (i) it ranked first on the source-backed SME-3 subset under recall $+$ precision$/5$ subject to recall $\ge 80\%$ (0.951 vs 0.944 for v5b; precision 58.8\% vs 55.6\%, with fewer false flags at T3/T4, 5 vs 7), (ii) the verdicts were stable under prompt perturbation: adding the three pattern guardrails to v5b (yielding v5d) caught the identical 13 true positives on the dev pool, item for item, and changed the false-positive count by one (12 to 13), and (iii) the flag rate was within the 15--25\% band that downstream SME re-review could absorb for the 837-item pre-audit candidate pool (10 items were subsequently SME-killed, leaving the 827-item released set). After lock, the prompt text, the auditor model (GPT-5.4 at \texttt{model\_reasoning\_effort=xhigh}), the structured-output schema (\texttt{schema\_v5d.json}), and the source-loader caps (140K bytes per section, 500K total) were frozen and applied unchanged to DNV TEST, the DNV selective audit split, the 12 CFR Part~217 pool, and the cross-vendor Sonnet 4.6 replay. No clause of the prompt was tuned against any of those splits.

\paragraph{What the loop does NOT claim.} The loop tunes the prompt \emph{against the dev pool's SME labels}; it does not produce a prompt that is provably optimal in any global sense. We rely on three external checks to detect over-fitting: (a) downstream agreement on a held-out TEST pool with a different SME-pair (Appendix~\ref{app:auditcalibration}), (b) cross-corpus transfer to 12 CFR Part~217 with no retuning (\S\ref{sec:release}), and (c) a cross-vendor replay against Claude Sonnet 4.6 to detect prompt-model entanglement (Appendix~\ref{app:auditcalibration}). The \emph{construction} of the prompt is SME-supervised; the \emph{evaluation} of the locked prompt is on splits no one in the loop has seen.

\paragraph{Reproducibility pointers.} The locked v5d audit prompt and its driver are released:

\begin{itemize}
\item Verbatim locked prompt: \texttt{prompts/v5d\_audit.md} in the GitHub release, which reproduces the four-block assembly used at release.
\item Audit driver: \texttt{pipeline/audit/auto\_gt\_audit.py} (codex / OpenAI-compatible CLI invocation, structured-output schema enforcement) with prompt templates in \texttt{pipeline/audit/gt\_audit\_prompts.py}.
\end{itemize}
The prompt-version intermediates (v1, v2, v3, v5a/b/c), their per-version verdicts and the SME consensus dev labels they were tuned against are retained internally to preserve audit-slate integrity (\S\ref{sec:release}); the ablation summary in Table~\ref{tab:v5d-ablation-app} reports the per-version numbers needed to motivate v5d's lock point.

\section{Pilot performance}
\label{app:pilot-panel}

\begin{figure}[h]
\centering
\includegraphics[width=\linewidth]{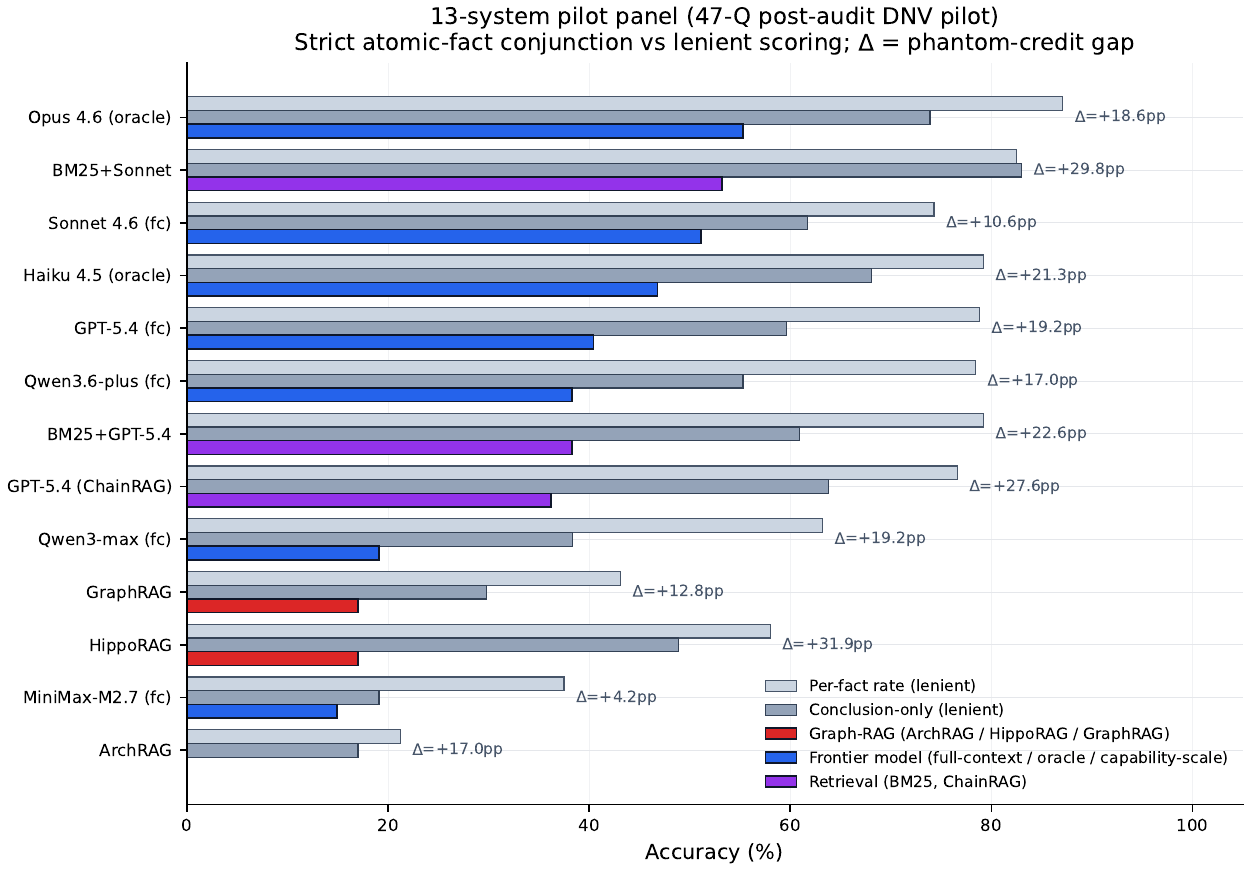}
\caption{Pilot performance: per-fact, conclusion-only, and strict atomic-fact conjunction across 13 systems; $\Delta$ on the right is the phantom-credit gap.}
\label{fig:pilot-panel}
\end{figure}

This appendix expands \S\ref{sec:strict}: the same 47-Q post-audit-and-repair DNV pilot, evaluated over 13 systems (Table~\ref{tab:pilot-panel}, Figure~\ref{fig:pilot-panel}). The panel spans Anthropic's three-tier capability scale (Opus 4.6~\citep{opus46} / Sonnet / Haiku 4.5~\citep{haiku45}), four frontier model families (Sonnet, GPT-5.4, Qwen3.6-Plus and Qwen3-Max~\citep{qwen3max}, MiniMax) under multiple context conditions (\texttt{full\_context}, BM25, ChainRAG), and three published graph-RAG variants (ArchRAG, HippoRAG, GraphRAG). The two \emph{(oracle)} rows use the gold-chain oracle condition: the reader receives only the full text of the item's anchor section and of every section on its gold reference chain, in document order, with the same prompt and judge and no retrieval. \emph{ChainRAG} is a custom RegBench baseline (released alongside the artefact): BM25 retrieves the top-5 anchor sections, three cross-reference regexes follow exactly one hop into the referenced sections, and the concatenation (anchor + 1-hop referents, capped at 400K characters) is fed to the reader. It is included as a structural baseline that follows explicit references while retaining clause text. For each system we report three quantities: per-fact rate (lenient: average across required facts), conclusion-only rate (lenient: just the final verdict fact), and strict accuracy (the RegBench scoring rule: every required fact present). The phantom-credit gap is conclusion $-$ strict: the share of answers whose verdict is credited but whose required derivation detail is not.

\begin{table}[h]
\centering
\footnotesize
\setlength{\tabcolsep}{6pt}
\renewcommand{\arraystretch}{1.1}
\caption{Pilot performance on the 47-Q post-audit DNV pilot. Graph-RAG rows are highlighted.}
\label{tab:pilot-panel}
\begin{tabular}{l rrrr}
\toprule
System (47-Q post-audit DNV pilot) & Per-fact & Conclusion & \textbf{Strict} & Phantom credit \\
\midrule
Opus 4.6 (oracle)            & 87.1\% & 73.9\% & \textbf{55.3\%} & 18.6pp \\
BM25+Sonnet 4.6                  & 82.5\% & 83.0\% & \textbf{53.2\%} & 29.8pp \\
Sonnet 4.6 (\texttt{fc})     & 74.3\% & 61.7\% & \textbf{51.1\%} & 10.6pp \\
Haiku 4.5 (oracle)           & 79.2\% & 68.1\% & \textbf{46.8\%} & 21.3pp \\
GPT-5.4 (\texttt{fc})        & 78.8\% & 59.6\% & \textbf{40.4\%} & 19.1pp \\
BM25+GPT-5.4                 & 79.2\% & 60.9\% & \textbf{38.3\%} & 22.6pp \\
Qwen3.6-Plus (\texttt{fc})   & 78.4\% & 55.3\% & \textbf{38.3\%} & 17.0pp \\
GPT-5.4 (ChainRAG)           & 76.6\% & 63.8\% & \textbf{36.2\%} & 27.7pp \\
Qwen3-Max (\texttt{fc})      & 63.2\% & 38.3\% & \textbf{19.1\%} & 19.1pp \\
\rowcolor{gray!10} HippoRAG~\citep{hipporag}                     & 58.0\% & 48.9\% & \textbf{17.0\%} & 31.9pp \\
\rowcolor{gray!10} GraphRAG~\citep{graphrag}                     & 43.1\% & 29.8\% & \textbf{17.0\%} & 12.8pp \\
MiniMax-M2.7 (\texttt{fc})   & 37.5\% & 19.1\% & \textbf{14.9\%} &  4.3pp \\
\rowcolor{gray!10} ArchRAG~\citep{archrag}                      & 21.2\% & 17.0\% &  \textbf{0.0\%} & 17.0pp \\
\bottomrule
\end{tabular}
\end{table}

\paragraph{Phantom-credit gap.} Across the panel, the phantom-credit gap (conclusion $-$ strict) has median $\approx 19$pp and ranges from 4.3pp (MiniMax) to 31.9pp (HippoRAG). Conclusion-only scoring reports higher scores by this margin on the pilot. We read the gap as uncredited derivation detail rather than as a count of undeserved correct verdicts: it includes verdicts reached without the required chain, but also correct, concise derivations that omit an intermediate fact, which strict atomic-fact conjunction marks incorrect by design (\S\ref{sec:taskformulation}). The answer-key sensitivity study (Appendix~\ref{app:independence}) shows that how facts are segmented does not drive the scores, but it does not separate these two cases.

\paragraph{Graph-RAG in the pilot.} Three published graph-RAG methods score near the bottom of the pilot's strict ranking: ArchRAG~\citep{archrag} 0\%, HippoRAG~\citep{hipporag} 17.0\%, and GraphRAG~\citep{graphrag} 17.0\%, against 53.2\% for BM25 retrieval with a Sonnet reader. These pilot runs differ in reader as well as retrieval: HippoRAG and GraphRAG used a Claude Haiku 4.5 reader and ArchRAG a Sonnet 4.6 reader. The pilot therefore does not isolate the cause of the gap.

\paragraph{Same-reader comparison on the full scale pool.} We hold the reader fixed in a second comparison on all 499 DNV and all 281 Part~217 items: HippoRAG and GraphRAG retrieve over the same corpus as BM25 with their own retrieval, and every arm shares one reader (Sonnet 4.6), one answer prompt (the BM25 arm's) and one judge (Table~\ref{tab:graphrag-reader}, Appendix~\ref{app:construct}); HippoRAG's index-time LLM and rerank filter remain Haiku 4.5. On both corpora, HippoRAG retrieval does not differ significantly from BM25 (DNV 47.5\% vs 44.5\% strict, paired McNemar $p=0.22$; Part~217 53.7\% vs 56.9\%, $p=0.34$). GraphRAG's local-search context, which supplies entity, relation and community summaries alongside text units, falls well below BM25 on both corpora (DNV 26.3\%, $p<10^{-12}$; Part~217 40.6\%, $p<10^{-6}$) and at every tier. The outcome thus depends on what a graph retriever passes to the reader, not on graph-based retrieval as a class. ArchRAG is reported at pilot scale only.

\paragraph{Scope and caveats.} The 13-system panel is scoped to the 47-Q DNV post-audit pilot to keep the comparison tractable; apart from the same-reader comparison above, its results are not benchmark-wide. Per-fact, conclusion, and strict numbers come from the same Sonnet 4.6 judge used in \S\ref{sec:frontier} and pass the SME calibration in \S\ref{sec:setup} / Appendix~\ref{app:crossjudge}.

\section{Cross-judge stability}
\label{app:crossjudge}

Beyond the full-leaderboard cross-judge (\S\ref{sec:independence}), we replay a third judge vendor on the 47 released pilot items: GPT-5.4 at medium effort and DeepSeek-v4-pro each replace Sonnet 4.6 across all 12 model--condition pairings, with the same prompt. Throughout, an answer is strict-correct when the judge marks every required fact present, the definition used for the primary judge. On the 3{,}295 fact verdicts shared by the three judges (primary-judge verdicts as recorded at pilot annotation time), pairwise agreement is 95.5\% (Sonnet--DeepSeek), 94.7\% (Sonnet--GPT-5.4) and 95.8\% (DeepSeek--GPT-5.4); per pairing, GPT-5.4 agrees with the primary judge at 89.6--97.9\%. GPT-5.4's disagreements with the primary judge are mostly strict (149 strict vs 26 lenient), yet it preserves the strict ordering of all pairings (Kendall $\tau=1.000$ over the 60 untied pairs), and the three graph-RAG variants stay at or below 14.9\% strict under both replacement judges. Ordinal claims therefore survive a change of judge vendor, while absolute fact-presence rates remain calibrated to the primary judge.

\section{Memorisation rule-out (closed-book)}
\label{app:closedbook}

We rule out regulation-memorisation as a confound for RegBench performance by evaluating models without source text. Closed-book strict accuracy on the 47-Q post-audit-and-repair DNV pilot is \textbf{0\%} across the two Anthropic model families we evaluated (Sonnet 4.6, Haiku 4.5): no model strict-solves a single item from the scenario alone (the original closed-book run covered the 49-Q pre-kill pool with the same 0\% rate; restricting to the released 47-Q pool leaves the rate unchanged). Source use, not regulation memorisation, drives the leaderboard rates reported in \S\ref{sec:frontier}. Scenarios are LLM-synthesised after the source-corpus snapshots, so item-level contamination is precluded by construction; latent pattern memorisation (e.g., a model having seen Basel-style capital-instrument fact patterns during pre-training) is not addressed by closed-book and remains an open post-release leakage-monitoring item. The closed-book runner is released with the pipeline source (\texttt{pipeline/baselines/run\_closedbook\_baseline.py}).

\section{Tier-schema instantiation per corpus}
\label{app:tier-mapping}

The tier schema in \S\ref{sec:taskformulation} is corpus-independent in form: it labels chains by the topological scope of cross-references they traverse (single-clause; single-section requiring table/formula/branch; cross-section in same chapter; cross-chapter in same Part; cross-Part / cross-volume). What differs across corpora is which level of the corpus's native hierarchy fills each schema slot. This appendix documents that mapping so cross-corpus tier comparisons are read against a shared structural definition.

\paragraph{Hierarchy mapping.} Table~\ref{tab:tier-instantiation} gives the per-corpus instantiation.

\begin{table}[h]
\caption{Tier-schema instantiation per corpus. Each row maps a corpus-independent schema slot to the structural unit of the corpus that fills it, so cross-corpus tier comparisons read against a shared structural definition.}
\label{tab:tier-instantiation}
\centering\footnotesize
\setlength{\tabcolsep}{8pt}
\renewcommand{\arraystretch}{1.15}
\begin{tabular}{@{}lll@{}}
\toprule
Schema slot & DNV Ship Rules & 12 CFR Part~217 \\
\midrule
Section     & Section (e.g., \texttt{Sec5})        & Section (e.g., \texttt{217.132}) \\
Chapter     & Chapter (e.g., \texttt{Ch12})        & Subpart (e.g., \texttt{SubpartE}) \\
Part        & Part (e.g., \texttt{Pt3})            & Part 217 (entire in-scope corpus) \\
\bottomrule
\end{tabular}
\end{table}

\noindent In this paper, the Basel corpus is the U.S. federal banking regulation \emph{12 CFR Part~217} (Regulation Q)~\citep{frb12cfr217}, a multi-Subpart rule implementing the Basel III framework~\citep{baseliii} rather than a single section. Sections are atomic in both corpora; the schema's \emph{chapter} slot is filled by a DNV Chapter or a Basel Subpart of Part~217.

\paragraph{Concrete chain examples (released items).}

\begin{itemize}
\item \textbf{T2 (cross-section, same chapter).}
\begin{itemize}
\item DNV \texttt{F500\_0012}: \texttt{Pt3.Ch12.Sec10 $\to$ Sec1 $\to$ Sec3} --- all within \texttt{Pt3.Ch12}.
\item Basel \texttt{B\_T2\_0000}: \texttt{Pt217.SubpartE.Sec217.132 $\to$ Sec217.135 $\to$ Sec217.142}; \texttt{kinds = same\_subpart, same\_subpart}.
\end{itemize}
\item \textbf{T3 (cross-chapter, same Part).}
\begin{itemize}
\item DNV \texttt{F500\_0080}: \texttt{Pt3.Ch10.Sec4 $\to$ Pt3.Ch4.Sec6 $\to$ Pt3.Ch4.Sec3} --- crosses \texttt{Ch10}$\to$\texttt{Ch4} within \texttt{Pt3}.
\item Basel \texttt{B\_T3\_0075}: \texttt{Pt217.SubpartF.Sec217.207 $\to$ Sec217.210 $\to$ Pt217.SubpartA.Sec217.2}; \texttt{kinds = same\_subpart, cross\_subpart}.
\end{itemize}
\item \textbf{T4 (cross-Part / cross-volume).}
\begin{itemize}
\item DNV \texttt{F500\_0132}: \texttt{Pt3.Ch13.Sec1 $\to$ Pt3.Ch8.Sec2 $\to$ Pt3.Ch3.Sec6 $\to$ Pt5.Ch2.Sec2} --- crosses \texttt{Pt3}$\to$\texttt{Pt5}.
\item Basel: not populated. T4 chains would leave Part~217, which is the in-scope corpus, and are excluded (\S\ref{sec:composition}).
\end{itemize}
\end{itemize}

\paragraph{Encoding in the released artefact.}
The chain object on each released item carries a \texttt{kinds} field whose values name the corpus-specific edge type traversed at each hop (\texttt{within\_section}, \texttt{same\_subpart}, \texttt{cross\_subpart} for Basel; \texttt{within\_chapter}, \texttt{cross\_chapter}, \texttt{cross\_part} for DNV), so the schema-slot mapping is recoverable directly from the data without consulting this table.

\paragraph{Reading cross-corpus tier results.}
Because the schema slots bind to different native hierarchy levels, two items at the same tier in different corpora are matched on \emph{topological scope} (e.g., both are cross-section within the chapter-equivalent unit), not on absolute clause count, source-text length, or domain difficulty. Cross-corpus claims in this paper therefore report shapes (clear tier degradation as tier increases; per-tier model rankings) rather than direct absolute comparisons; absolute levels are reported within each corpus.

\section{Independence checks: protocols and full results}
\label{app:independence}

\begin{table}[h]
\caption{Robustness checks on model judging and construction. Each row states a way the models in the pipeline could bias the leaderboard, the test applied, and the outcome.}
\label{tab:independence}
\centering
\footnotesize
\setlength{\tabcolsep}{4pt}
\renewcommand{\arraystretch}{1.15}
\begin{tabular}{p{0.24\linewidth} p{0.33\linewidth} p{0.37\linewidth}}
\toprule
\textbf{Threat} & \textbf{Test} & \textbf{Outcome} \\
\midrule
Scores depend on the judge & Cross-judge re-scores every answer of 7 systems on both corpora (5{,}460 answers) & 40/42 pairwise orderings preserved; both swaps between tied systems \\
Judge favours its own model & SME fact labels (2{,}453) split by answering model & Lenient errors 0.29\% (2/693) on Sonnet answers vs 0.09\% (1/1{,}092) elsewhere; Fisher $p=0.56$ \\
Generator favours its own model & 65 SME-audited items generated by DeepSeek-v4-pro (13 per tier), cross-judge scored & Sonnet 4.6 still leads (56.9\%) ahead of Qwen3.6-Plus (52.3\%), GPT-5.6-sol (49.2\%), GPT-5.4 (44.6\%) \\
Keys fit one decomposition & 143 DNV and 281 Basel keys re-segmented and certified interchangeable by SMEs; answers and judge held fixed & No significant shift on either corpus (all $|\Delta|\le3.5$pp, exact McNemar $p\ge0.13$, all 95\% CIs include 0); Basel ranking identical, DNV's one discordant pair lies in a group of four systems within 1.4pp \\
Audit agreement reflects SMEs seeing v5d & Agreement restricted to DNV slices where v5d output was hidden & 97.3\% item (145/149, DNV pilot $+$ TRAIN); 98.9\% fact (561/567, held-out TEST) \\
\bottomrule
\end{tabular}
\end{table}

\paragraph{Cross-judge re-scoring.} DeepSeek-v4-pro re-scores every leaderboard answer (7 systems on both corpora, 5{,}460 answers) from the frozen model outputs, with the judge prompt and required facts held identical to the primary pass (decoding in Appendix~\ref{app:reproducibility}); no evaluated model is re-run. Replies whose reasoning exhausted the output budget before any verdict was emitted are re-queried with a larger budget, so coverage is complete. Relative to the primary judge, every system moves down, by 0.4 to 7.5pp (Table~\ref{tab:leaderboard}). On each corpus 20 of the 21 pairwise orderings are preserved (Kendall $\tau=0.905$). The two exceptions are BM25+Sonnet vs Sonnet \texttt{fc} on DNV (primary 222 vs 220 correct, cross-judge 204 vs 207; $p>0.10$ under both judges) and GPT-5.6-sol vs BM25+Sonnet on Basel (primary 158 vs 160, discordant items 43 vs 45, $p=0.92$; cross-judge 148 vs 140, $p=0.48$).

\paragraph{Self-preference of the primary judge.} We split the 2{,}453 SME-1 fact labels by the model that wrote the answer. A \emph{lenient} judge error (the judge credits a fact the expert marked absent) is the self-favouring direction and can only occur where the judge says present. Normalised by that opportunity, the lenient rate is 0.29\% (2/693) on answers written by Sonnet 4.6 (full-context, oracle, and BM25 reader) and 0.09\% (1/1{,}092) on the other nine pairings, a difference of 0.20pp (Fisher exact $p=0.56$). The judge's remaining six disagreements with SME-1 are strict.

\paragraph{Cross-judge validation.} On the same pilot labels the cross-judge agrees with SME-1 at 96.0\% (2{,}274/2{,}369) and with SME-2 at 94.7\% (2{,}134/2{,}254). Its disagreements are mostly strict: 70 strict vs 25 lenient against SME-1 and 91 vs 29 against SME-2.

\paragraph{Generator swap.} To test whether the generating model favours itself, DeepSeek-v4-pro replaced Sonnet 4.6 as the scenario generator in the unchanged pipeline. The resulting items were audited by SMEs against source, giving 65 items (13 per tier), and the panel was scored by the cross-judge: Sonnet 4.6 37/65 (56.9\%), Qwen3.6-Plus 34/65 (52.3\%), GPT-5.6-sol 32/65 (49.2\%), GPT-5.4 29/65 (44.6\%). Sonnet 4.6 therefore remains competitive on items it did not write. Absolute scores are higher than on the release because these items are easier: required facts are shorter (84 vs 115 characters on average) and fewer (5.02 per item vs 5.68 on the released DNV scale pool).

\paragraph{Answer-key sensitivity.} With model answers and the judge (DeepSeek-v4-pro) held fixed, only the answer key varies. On DNV, DeepSeek-v4-pro proposed at most one revision per released item and four SMEs adjudicated each proposal (accept/reject, nothing pre-selected); we analyse the 143 items whose revision an SME certified as interchangeable with the released key (a merge, split or rewording that preserves the requirement). On Basel, every one of the 281 items received one balanced operation: \emph{recompose} (same requirements and fact count, new wording and boundaries), \emph{compress} (merge two adjacent facts) or \emph{dilute} (split one fact); SMEs certified all 281 perturbed keys as interchangeable in a randomised, unlabelled side-by-side comparison, one reviewer per item. Table~\ref{tab:keysens} gives the results. Across the seven leaderboard systems, DNV item-level strict verdicts agree on 911/1001 (91.0\%) system-item pairs and the rank correlation is $\rho=0.900$ (Kendall $\tau_b=0.850$); the single discordant pair (GPT-5.4 and BM25+Sonnet) lies inside a group of four systems within 1.4pp of each other. On Basel the ranking is unchanged ($\rho=\tau_b=1$) and item-level agreement is 92.0\%, 92.6\% and 94.7\% for the three operations. No system's strict accuracy changes significantly on either corpus (exact McNemar $p\ge0.13$).

\begin{table}[h]
\caption{Strict accuracy (\%) under the released key and an SME-certified interchangeable key, judge and answers held fixed. $\Delta$ with paired 95\% CI; exact McNemar $p$.}
\label{tab:keysens}
\centering
\scriptsize
\setlength{\tabcolsep}{4pt}
\begin{tabular}{l ccc c ccc c}
\toprule
& \multicolumn{4}{c}{\textbf{DNV} (143 items)} & \multicolumn{4}{c}{\textbf{Basel} (281 items)} \\
\cmidrule(lr){2-5}\cmidrule(lr){6-9}
System & Released & Perturbed & $\Delta$ [95\% CI] & $p$ & Released & Perturbed & $\Delta$ [95\% CI] & $p$ \\
\midrule
Sonnet 4.6 \texttt{fc} & 39.2 & 38.5 & $-0.7$ [$-4.8$, $+3.4$] & 1.000 & 47.0 & 46.3 & $-0.7$ [$-4.1$, $+2.7$] & 0.839 \\
BM25+Sonnet 4.6 & 37.8 & 38.5 & $+0.7$ [$-3.8$, $+5.2$] & 1.000 & 49.8 & 51.6 & $+1.8$ [$-2.0$, $+5.5$] & 0.458 \\
GPT-5.4 \texttt{fc} & 38.5 & 37.8 & $-0.7$ [$-5.6$, $+4.2$] & 1.000 & 37.7 & 40.6 & $+2.8$ [$-0.4$, $+6.1$] & 0.134 \\
GPT-5.6-sol \texttt{fc} & 37.8 & 36.4 & $-1.4$ [$-7.5$, $+4.7$] & 0.824 & 52.7 & 52.7 & $\pm0.0$ [$-2.2$, $+2.2$] & 1.000 \\
GPT-5.6-terra \texttt{fc} & 34.3 & 30.8 & $-3.5$ [$-8.8$, $+1.8$] & 0.302 & 43.4 & 41.6 & $-1.8$ [$-5.0$, $+1.4$] & 0.383 \\
Qwen3.6-Plus \texttt{fc} & 27.3 & 30.1 & $+2.8$ [$-2.3$, $+7.9$] & 0.424 & 28.8 & 28.8 & $\pm0.0$ [$-3.0$, $+3.0$] & 1.000 \\
MiniMax-M2.7 \texttt{fc} & 14.0 & 14.0 & $\pm0.0$ [$-3.9$, $+3.9$] & 1.000 & 16.7 & 16.7 & $\pm0.0$ [$-2.4$, $+2.4$] & 1.000 \\
\bottomrule
\end{tabular}
\end{table}

\paragraph{Audit agreement by visibility of v5d output.} Table~\ref{tab:visibility} separates the v5d--SME agreement figures by what annotators could see. Only the DNV slices contain labels made without v5d's output; the Basel reviewers saw v5d's per-fact verdicts and reasons, and the DNV TRAIN facts include 49 re-reviewed with v5d's cited clauses visible. An SME ``uncertain'' is counted as disagreement (counting it as agreement moves 1{,}107 to 1{,}108). TRAIN is also part of the data from which v5d's rules were derived, which is why the held-out TEST rows are the primary evidence.

\begin{table}[h]
\caption{v5d--SME agreement by slice and by whether v5d's output was visible to the annotator.}
\label{tab:visibility}
\centering
\scriptsize
\setlength{\tabcolsep}{4pt}
\begin{tabular}{l l c c}
\toprule
Level & Slice & Agreement & v5d output visible \\
\midrule
Fact & DNV held-out TEST (567 facts) & 561/567 = 98.9\% & No \\
Fact & DNV TRAIN + TEST (1{,}117 facts) & 1{,}107/1{,}117 = 99.1\% & No, except 49 re-reviewed facts \\
Fact & Basel audited slice (478 facts) & 453/478 = 94.8\% & Yes \\
Item & DNV pilot + TRAIN (149 items) & 145/149 = 97.3\% & No \\
Item & DNV held-out TEST (100 items) & 99/100 = 99.0\% & Yes (item-level disposition) \\
Item & Basel audited slice (79 items) & 76/79 = 96.2\% & Yes \\
\bottomrule
\end{tabular}
\end{table}

\section{Construct-validity analyses}
\label{app:construct}

This appendix reports the analyses that separate what RegBench tiers measure: cross-reference evidence discovery and composition. Unless stated otherwise, all results are on the leaderboard pools (DNV $N=499$, 12 CFR Part~217 $N=281$), use the primary judge (Sonnet 4.6) and strict atomic-fact scoring, and count an unparseable judge reply as incorrect, as in the leaderboard. Paired tests are exact two-sided McNemar tests on the same items; ``$+a/{-b}$'' gives the discordant counts (items correct only in the second condition / only in the first).

\subsection{Gold-chain oracle}
\label{app:construct-oracle}

\paragraph{Definition.} In the \texttt{oracle} condition the reader receives the full text of the item's anchor section and of every section on its gold reference chain, in document order, and nothing else. The answer prompt, the judge and the scoring are those of the \texttt{full\_context} arm, and there is no retrieval step. Gold contexts are short compared with the 600K-character full-context input: the median is about 20K characters at DNV T0/T1 and 121K at DNV T4, and 4--5K at Basel T0/T1 and 122K at Basel T3. GPT-5.6-sol and GPT-5.6-terra ran both conditions through the same interface (Codex CLI) at the same reasoning effort (medium and high). Qwen3.6-Plus ran both conditions through the same endpoint and settings (temperature 0, thinking disabled, as in its full-context run). GPT-5.4's oracle run used the OpenAI API at reasoning effort medium, whereas its full-context run used the Codex CLI with no effort setting sent, i.e.\ at the model's default (high); the lower effort is therefore on the oracle side. Sonnet 4.6's oracle run used the Anthropic batch API with the same model as its full-context run.

Table~\ref{tab:oracle-full} gives strict accuracy by tier under both conditions for the five models; Table~\ref{tab:oracle-main} in the main text summarises it. Gains are large and significant for every model at the deepest tiers (DNV T3/T4, Basel T3). At T0--T2, gains are smaller and model-dependent: mostly non-significant for the three GPT models, but significant for Sonnet 4.6 (DNV T1--T2, Basel T0--T2) and Qwen3.6-Plus (DNV T0, Basel T0--T2), for which locating evidence in a long context is a further cost. A decline with tier remains under the oracle on both corpora.

\begin{table}[h]
\caption{Strict accuracy (\%) by tier under practitioner-scope full context and under the gold-chain oracle, for the same model, items, prompt and judge. $p$: exact McNemar, full context vs oracle; $+a/{-b}$: items correct only under the oracle / only under full context. Length-matched: the oracle input padded with unmarked non-gold sections to about 120K characters. DNV tier sizes 100/100/100/99/100; Basel 69/70/71/71.}
\label{tab:oracle-full}
\centering
\scriptsize
\setlength{\tabcolsep}{3.5pt}
\begin{tabular}{l l cccccc}
\toprule
Model & Row & T0 & T1 & T2 & T3 & T4 & All \\
\midrule
\multicolumn{8}{l}{\textbf{DNV} ($N=499$)} \\
GPT-5.6-sol & full context & 73.0 & 66.0 & 55.0 & 43.4 & 9.0 & 49.3 \\
 & oracle & 73.0 & 71.0 & 60.0 & 63.6 & 50.0 & 63.5 \\
 & $p$ & 1.00 & 0.27 & 0.36 & $1.8{\times}10^{-4}$ & $1.0{\times}10^{-11}$ & $3.5{\times}10^{-11}$ \\
 & $+a/{-b}$ & $+8/{-8}$ & $+9/{-4}$ & $+12/{-7}$ & $+24/{-4}$ & $+42/{-1}$ & $+95/{-24}$ \\
 & length-matched & 77.0 & 72.0 & 56.0 & 57.6 & 50.0 & 62.5 \\
\addlinespace
GPT-5.6-terra & full context & 64.0 & 58.0 & 46.0 & 30.3 & 4.0 & 40.5 \\
 & oracle & 71.0 & 57.0 & 49.0 & 52.5 & 37.0 & 53.3 \\
 & $p$ & 0.17 & 1.00 & 0.65 & $1.1{\times}10^{-4}$ & $2.1{\times}10^{-9}$ & $1.3{\times}10^{-8}$ \\
 & $+a/{-b}$ & $+13/{-6}$ & $+11/{-12}$ & $+11/{-8}$ & $+27/{-5}$ & $+34/{-1}$ & $+96/{-32}$ \\
 & length-matched & 69.0 & 63.0 & 45.0 & 53.5 & 38.0 & 53.7 \\
\addlinespace
GPT-5.4 & full context & 65.0 & 63.0 & 48.0 & 32.3 & 7.0 & 43.1 \\
 & oracle & 77.0 & 68.0 & 56.0 & 60.6 & 44.0 & 61.1 \\
 & $p$ & 0.0042 & 0.27 & 0.12 & $5.8{\times}10^{-8}$ & $7.8{\times}10^{-10}$ & $8.3{\times}10^{-18}$ \\
 & $+a/{-b}$ & $+14/{-2}$ & $+9/{-4}$ & $+14/{-6}$ & $+29/{-1}$ & $+39/{-2}$ & $+105/{-15}$ \\
 & length-matched & 76.0 & 73.0 & 55.0 & 58.6 & 48.0 & 62.1 \\
\addlinespace
Sonnet 4.6 & full context & 73.0 & 67.0 & 49.0 & 28.3 & 3.0 & 44.1 \\
 & oracle & 81.0 & 85.0 & 66.0 & 59.6 & 55.0 & 69.3 \\
 & $p$ & 0.12 & $2.8{\times}10^{-4}$ & $9.1{\times}10^{-4}$ & $3.1{\times}10^{-6}$ & $6.1{\times}10^{-15}$ & $1.8{\times}10^{-24}$ \\
 & $+a/{-b}$ & $+14/{-6}$ & $+21/{-3}$ & $+21/{-4}$ & $+38/{-7}$ & $+53/{-1}$ & $+147/{-21}$ \\
 & length-matched & 70.0 & 82.0 & 64.0 & 68.7 & 58.0 & 68.5 \\
\addlinespace
Qwen3.6-Plus & full context & 57.0 & 53.0 & 36.0 & 29.3 & 4.0 & 35.9 \\
 & oracle & 72.0 & 61.0 & 41.0 & 51.5 & 41.0 & 53.3 \\
 & $p$ & 0.0059 & 0.13 & 0.42 & $1.0{\times}10^{-5}$ & $1.5{\times}10^{-10}$ & $4.0{\times}10^{-14}$ \\
 & $+a/{-b}$ & $+21/{-6}$ & $+15/{-7}$ & $+15/{-10}$ & $+24/{-2}$ & $+38/{-1}$ & $+113/{-26}$ \\
 & length-matched & 64.0 & 59.0 & 46.0 & 52.5 & 36.0 & 51.5 \\
\midrule
\multicolumn{8}{l}{\textbf{12 CFR Part 217} ($N=281$)} \\
GPT-5.6-sol & full context & 72.5 & 71.4 & 49.3 & 32.4 & -- & 56.2 \\
 & oracle & 81.2 & 78.6 & 56.3 & 47.9 & -- & 65.8 \\
 & $p$ & 0.15 & 0.18 & 0.27 & 0.019 & -- & $2.7{\times}10^{-4}$ \\
 & $+a/{-b}$ & $+9/{-3}$ & $+7/{-2}$ & $+9/{-4}$ & $+15/{-4}$ & -- & $+40/{-13}$ \\
 & length-matched & 75.4 & 78.6 & 57.7 & 49.3 & -- & 65.1 \\
\addlinespace
GPT-5.6-terra & full context & 71.0 & 61.4 & 39.4 & 26.8 & -- & 49.5 \\
 & oracle & 65.2 & 61.4 & 33.8 & 42.3 & -- & 50.5 \\
 & $p$ & 0.42 & 1.00 & 0.54 & 0.035 & -- & 0.82 \\
 & $+a/{-b}$ & $+5/{-9}$ & $+6/{-6}$ & $+10/{-14}$ & $+17/{-6}$ & -- & $+38/{-35}$ \\
 & length-matched & 71.0 & 64.3 & 36.6 & 32.4 & -- & 50.9 \\
\addlinespace
GPT-5.4 & full context & 59.4 & 61.4 & 36.6 & 23.9 & -- & 45.2 \\
 & oracle & 72.5 & 70.0 & 50.7 & 42.3 & -- & 58.7 \\
 & $p$ & 0.064 & 0.21 & 0.041 & 0.015 & -- & $2.5{\times}10^{-5}$ \\
 & $+a/{-b}$ & $+14/{-5}$ & $+11/{-5}$ & $+15/{-5}$ & $+19/{-6}$ & -- & $+59/{-21}$ \\
 & length-matched & 69.6 & 80.0 & 52.1 & 43.7 & -- & 61.2 \\
\addlinespace
Sonnet 4.6 & full context & 71.0 & 68.6 & 38.0 & 31.0 & -- & 52.0 \\
 & oracle & 89.9 & 84.3 & 70.4 & 64.8 & -- & 77.2 \\
 & $p$ & 0.0023 & 0.013 & $1.5{\times}10^{-6}$ & $8.0{\times}10^{-7}$ & -- & $2.8{\times}10^{-16}$ \\
 & $+a/{-b}$ & $+15/{-2}$ & $+14/{-3}$ & $+24/{-1}$ & $+25/{-1}$ & -- & $+78/{-7}$ \\
 & length-matched & 81.2 & 88.6 & 66.2 & 60.6 & -- & 74.0 \\
\addlinespace
Qwen3.6-Plus & full context & 46.4 & 57.1 & 23.9 & 15.5 & -- & 35.6 \\
 & oracle & 73.9 & 71.4 & 36.6 & 32.4 & -- & 53.4 \\
 & $p$ & $1.6{\times}10^{-4}$ & 0.013 & 0.049 & 0.0075 & -- & $2.9{\times}10^{-9}$ \\
 & $+a/{-b}$ & $+22/{-3}$ & $+12/{-2}$ & $+13/{-4}$ & $+15/{-3}$ & -- & $+62/{-12}$ \\
 & length-matched & 59.4 & 67.1 & 38.0 & 25.4 & -- & 47.3 \\
\bottomrule
\end{tabular}
\end{table}

\paragraph{Regression on the oracle condition.} To test whether the remaining decline reflects longer answer keys or longer gold contexts, we fit a logistic regression of oracle strict correctness on tier (linear), required-fact count, log gold-context length in characters (logged because it varies by orders of magnitude across items), and system fixed effects (GPT-5.4 as reference), pooling the five models (Table~\ref{tab:oracle-reg}). Tier remains significant on both corpora with either model-based or item-clustered standard errors.

\begin{table}[h]
\caption{Logistic regression of strict correctness under the gold-chain oracle (five models pooled; DNV 2{,}495 and Basel 1{,}405 model--item observations). Odds ratios with model-based 95\% CIs; $p$ from model-based and from item-clustered standard errors.}
\label{tab:oracle-reg}
\centering
\scriptsize
\setlength{\tabcolsep}{4pt}
\begin{tabular}{l ccc ccc}
\toprule
& \multicolumn{3}{c}{\textbf{DNV}} & \multicolumn{3}{c}{\textbf{12 CFR Part 217}} \\
\cmidrule(lr){2-4}\cmidrule(lr){5-7}
Term & OR [95\% CI] & $p$ & $p$ (clustered) & OR [95\% CI] & $p$ & $p$ (clustered) \\
\midrule
Tier (per level) & 0.86 [0.80, 0.93] & 0.0003 & 0.036 & 0.68 [0.59, 0.79] & $3{\times}10^{-7}$ & 0.001 \\
Required facts (per fact) & 0.74 [0.65, 0.84] & $3{\times}10^{-6}$ & 0.006 & 0.94 [0.81, 1.08] & 0.38 & 0.54 \\
log gold-context chars & 0.82 [0.74, 0.91] & 0.0001 & 0.029 & 0.90 [0.82, 0.97] & 0.009 & 0.098 \\
GPT-5.6-sol (vs GPT-5.4) & 1.11 [0.86, 1.45] & 0.42 & 0.21 & 1.39 [0.97, 1.99] & 0.070 & 0.012 \\
GPT-5.6-terra (vs GPT-5.4) & 0.71 [0.55, 0.92] & 0.010 & $3{\times}10^{-5}$ & 0.70 [0.49, 0.99] & 0.042 & 0.005 \\
Sonnet 4.6 (vs GPT-5.4) & 1.47 [1.12, 1.92] & 0.005 & $1{\times}10^{-4}$ & 2.55 [1.74, 3.74] & $1{\times}10^{-6}$ & $7{\times}10^{-10}$ \\
Qwen3.6-Plus (vs GPT-5.4) & 0.71 [0.55, 0.92] & 0.010 & $8{\times}10^{-5}$ & 0.79 [0.56, 1.12] & 0.18 & 0.091 \\
\bottomrule
\end{tabular}
\end{table}

\paragraph{Length-matched oracle.} Gold-context length rises with tier, so under the oracle tier and input length rise together. To separate the two by design, the length-matched oracle keeps each item's anchor and gold-chain sections intact and adds non-gold sections of the same corpus, drawn first from the same Part (DNV) or Subpart (12 CFR Part~217) in a fixed per-item random order, until the input reaches about 120K characters, the median gold context at DNV T4. All sections are unmarked and in document order, and the answer prompt and judge are unchanged. Because lower-tier gold contexts are shorter, they receive the most added text; median input length becomes 136--145K characters at every DNV tier and 127--131K at every Basel tier. All five models ran this condition with the same settings as their oracle runs (Table~\ref{tab:oracle-full}, length-matched rows). Pooling the five, the tier odds ratio (controlling for required-fact count, with system fixed effects; item-clustered 95\% CIs) is 0.78 [0.70, 0.87] on DNV and 0.60 [0.50, 0.71] on Basel under the oracle, 0.86 [0.75, 0.99] and 0.68 [0.54, 0.86] with log input length added (the model of Table~\ref{tab:oracle-reg}), and 0.81 [0.73, 0.91] and 0.60 [0.51, 0.72] under the length-matched oracle. Per model, the length-matched tier effect is significant for all five models on Basel and for four of five on DNV (Sonnet 4.6: OR 0.91, $p=0.21$). With input length equal by construction, the tier effect is nearly as strong as without any length control.

\subsection{BM25 gold-chain recall}
\label{app:construct-bm25}

Table~\ref{tab:bm25} measures, at section level, how much of each item's gold chain the BM25 top-10 retriever returns, and splits the BM25+Sonnet 4.6 strict accuracy by whether the complete chain was retrieved. The gold set is the anchor and every gold-chain section; DNV T0/T1 items have a single gold section. Complete-chain retrieval falls to between 15\% and 49.5\% at DNV T2--T4 and to 32--45\% at Basel T2--T3, and accuracy is much higher when the complete chain is retrieved (62.9\% vs 22.5\% on DNV; 73.5\% vs 33.0\% on Basel).

\begin{table}[h]
\caption{BM25 top-10 gold-chain recall by tier (section level) and BM25+Sonnet 4.6 strict accuracy split by whether every gold section was retrieved.}
\label{tab:bm25}
\centering
\scriptsize
\setlength{\tabcolsep}{4pt}
\begin{tabular}{l l cccccc}
\toprule
Corpus & Measure & T0 & T1 & T2 & T3 & T4 & All \\
\midrule
DNV & mean gold-chain recall (\%) & 89.0 & 89.0 & 63.4 & 78.5 & 64.9 & -- \\
 & full chain retrieved & 89/100 & 89/100 & 30/100 & 49/99 & 15/100 & 272/499 \\
 & strict, full chain retrieved & 65/89 & 64/89 & 14/30 & 24/49 & 4/15 & 171/272 (62.9\%) \\
 & strict, chain incomplete & 0/11 & 1/11 & 21/70 & 13/50 & 16/85 & 51/227 (22.5\%) \\
\midrule
Part 217 & mean gold-chain recall (\%) & 84.1 & 75.7 & 78.9 & 75.2 & -- & -- \\
 & full chain retrieved & 58/69 & 53/70 & 32/71 & 23/71 & -- & 166/281 \\
 & strict, full chain retrieved & 46/58 & 42/53 & 23/32 & 11/23 & -- & 122/166 (73.5\%) \\
 & strict, chain incomplete & 2/11 & 7/17 & 15/39 & 14/48 & -- & 38/115 (33.0\%) \\
\bottomrule
\end{tabular}
\end{table}

\subsection{Verdict accuracy and strict accuracy}
\label{app:construct-verdict}

For every leaderboard item we marked which required fact(s) state the final answer the question asks for: the compliance decision, the final value requested, or the requirement to be identified, one per part for multi-part questions (median three per item). The tags were proposed by an LLM (Sonnet 4.6) from the question and the required-fact list only, without any model answer, and spot-checked by the authors. A response is \emph{verdict-correct} if the judge marks every verdict fact present; this reuses the existing judge verdicts without re-judging. Table~\ref{tab:verdict} shows that for every system except MiniMax-M2.7, 26--49\% of strict failures still reach the correct verdict, so strict accuracy also requires the derivation to be stated. The pattern is the same under the DeepSeek-v4-pro cross-judge (\S\ref{sec:independence}), which reproduces the strict counts of Table~\ref{tab:leaderboard}: among the six systems above MiniMax-M2.7, the two with a Sonnet~4.6 reader have the lowest share of strict failures with a correct verdict under either judge (primary: DNV 26\% and 31\% vs 36--40\%, Part~217 36\% vs 46--49\%; cross-judge: DNV 27\% and 30\% vs 37--40\%, Part~217 34\% and 36\% vs 44--48\%). The difference therefore reflects how much of the derivation the answers state, not a preference of the judge.

\begin{table}[h]
\caption{Strict accuracy, verdict accuracy (\%), and the share of strict failures whose verdict facts are all present, per system and corpus (primary judge).}
\label{tab:verdict}
\centering
\scriptsize
\setlength{\tabcolsep}{4pt}
\begin{tabular}{l ccc ccc}
\toprule
& \multicolumn{3}{c}{\textbf{DNV} ($N=499$)} & \multicolumn{3}{c}{\textbf{12 CFR Part 217} ($N=281$)} \\
\cmidrule(lr){2-4}\cmidrule(lr){5-7}
System & Strict & Verdict & Failures w/ correct verdict & Strict & Verdict & Failures w/ correct verdict \\
\midrule
GPT-5.6-sol \texttt{fc} & 49.3 & 68.5 & 96/253 (37.9\%) & 56.2 & 76.5 & 57/123 (46.3\%) \\
BM25+Sonnet 4.6 & 44.5 & 61.9 & 87/277 (31.4\%) & 56.9 & 72.2 & 43/121 (35.5\%) \\
Sonnet 4.6 \texttt{fc} & 44.1 & 58.7 & 73/279 (26.2\%) & 52.0 & 69.4 & 49/135 (36.3\%) \\
GPT-5.4 \texttt{fc} & 43.1 & 63.3 & 101/284 (35.6\%) & 45.2 & 70.5 & 71/154 (46.1\%) \\
GPT-5.6-terra \texttt{fc} & 40.5 & 64.1 & 118/297 (39.7\%) & 49.5 & 74.4 & 70/142 (49.3\%) \\
Qwen3.6-Plus \texttt{fc} & 35.9 & 61.3 & 127/320 (39.7\%) & 35.6 & 67.3 & 89/181 (49.2\%) \\
MiniMax-M2.7 \texttt{fc} & 16.6 & 26.1 & 47/416 (11.3\%) & 17.1 & 24.2 & 20/233 (8.6\%) \\
\bottomrule
\end{tabular}
\end{table}

\subsection{Tier decline, fact count, and verdict versus completeness}
\label{app:construct-tier}

Required facts per item rise only modestly with tier (DNV T0--T4: 5.36, 5.45, 5.74, 5.83, 6.03; Part~217 T0--T3: 5.68, 5.77, 6.17, 6.03). In a logistic regression of strict correctness on tier, fact count and system fixed effects over the seven leaderboard systems, with item-clustered standard errors, the tier odds ratio is 0.54 per tier on DNV ($p=7{\times}10^{-29}$; 0.51 without the fact-count term) and 0.55 on Part~217 ($p=6{\times}10^{-14}$; 0.54 without it); the fact-count odds ratio is 0.68 on DNV ($p=0.0003$) and 0.92 on Part~217 ($p=0.37$). Table~\ref{tab:tier-decomp} decomposes strict accuracy into verdict accuracy and evidence completeness (the share of non-verdict facts present) for the five systems that ran both the full-context and the gold-chain oracle conditions on the same items, and reports the decline within items that have exactly six required facts. Verdict accuracy, which does not require the rest of the answer key to be stated, declines with tier as well, and controlling for fact count changes no slope by more than 1.3pp. With every gold section given, strict accuracy still falls with tier on both corpora (DNV 74.8\% at T0 to 45.4\% at T4; Part~217 76.5\% at T0 to 45.9\% at T3), and verdict accuracy falls less steeply (DNV 88.8\% to 76.2\%; Part~217 91.9\% to 73.8\%).

\begin{table}[h]
\caption{Tier decomposition (\%) for the five systems that ran both conditions (GPT-5.6-sol, GPT-5.6-terra, GPT-5.4, Sonnet 4.6, Qwen3.6-Plus), on the same items, under practitioner-scope full context and under the gold-chain oracle. Verdict: every verdict fact present. Completeness: mean share of non-verdict facts present (excluding items whose facts are all verdict facts and unparseable judge replies). Slope: tier coefficient (pp per tier) of a linear probability model with system fixed effects, with and without the required-fact count as covariate. Six-fact rows: strict accuracy for items with exactly six required facts, pooled over the seven leaderboard systems (six full-context runs and BM25+Sonnet 4.6).}
\label{tab:tier-decomp}
\centering
\scriptsize
\setlength{\tabcolsep}{4pt}
\begin{tabular}{l l ccccc cc}
\toprule
Corpus & Measure & T0 & T1 & T2 & T3 & T4 & Slope (controlled) & Slope (uncontrolled) \\
\midrule
DNV & strict, full context & 66.4 & 61.4 & 46.8 & 32.7 & 5.4 & $-13.9$ & $-15.1$ \\
 & strict, oracle & 74.8 & 68.4 & 54.4 & 57.6 & 45.4 & $-5.7$ & $-7.0$ \\
 & verdict, full context & 85.0 & 78.8 & 81.4 & 51.7 & 19.0 & $-14.9$ & $-15.9$ \\
 & verdict, oracle & 88.8 & 84.0 & 86.6 & 84.8 & 76.2 & $-1.6$ & $-2.4$ \\
 & completeness, full context & 86.8 & 82.1 & 76.9 & 64.0 & 37.7 & $-11.5$ & $-11.7$ \\
 & completeness, oracle & 90.4 & 86.5 & 80.8 & 84.2 & 76.6 & $-2.8$ & $-3.0$ \\
\addlinespace
 & strict, 6-fact items (7 systems) & 58.0 & 51.1 & 37.0 & 23.2 & 6.1 & & \\
 & \quad items in bin & 32 & 33 & 44 & 58 & 63 & & \\
\midrule
Part 217 & strict, full context & 64.1 & 64.0 & 37.5 & 25.9 & -- & $-13.9$ & $-14.1$ \\
 & strict, oracle & 76.5 & 73.1 & 49.6 & 45.9 & -- & $-11.2$ & $-11.5$ \\
 & verdict, full context & 85.5 & 78.9 & 68.2 & 54.4 & -- & $-10.6$ & $-10.4$ \\
 & verdict, oracle & 91.9 & 87.4 & 71.8 & 73.8 & -- & $-6.7$ & $-7.0$ \\
 & completeness, full context & 84.0 & 84.4 & 72.8 & 67.7 & -- & $-6.8$ & $-6.1$ \\
 & completeness, oracle & 91.4 & 89.3 & 80.8 & 81.7 & -- & $-4.1$ & $-3.8$ \\
\addlinespace
 & strict, 6-fact items (7 systems) & 53.7 & 59.5 & 31.8 & 26.8 & -- & & \\
 & \quad items in bin & 25 & 24 & 35 & 40 & -- & & \\
\bottomrule
\end{tabular}
\end{table}

\subsection{Same-reader graph-RAG comparison}
\label{app:construct-graphrag}

The pilot comparison in Appendix~\ref{app:pilot-panel} confounds retrieval with the reader. Table~\ref{tab:graphrag-reader} holds the reader fixed on all 499 DNV and all 281 Part~217 items: HippoRAG and GraphRAG run their own retrieval over the same corpus as BM25, and every arm then uses Sonnet 4.6 as reader with the BM25 arm's answer prompt and the same judge. HippoRAG keeps its index-time model (Haiku 4.5) for retrieval-stage filtering; GraphRAG supplies its local-search context (entity, relation and community summaries alongside text units). On both corpora, HippoRAG does not differ significantly from BM25 overall, with tier-level differences in both directions, while GraphRAG's local-search context is lower at every tier.

\begin{table}[h]
\caption{Strict accuracy (\%) on DNV ($N=499$) and Part~217 ($N=281$) with a common Sonnet 4.6 reader, answer prompt and judge; only retrieval differs. $p$: exact McNemar against BM25 retrieval; $+a/{-b}$: items correct only with the graph method / only with BM25. Unparseable judge replies are scored incorrect (DNV: one per graph arm; Part~217: one for HippoRAG, three for GraphRAG).}
\label{tab:graphrag-reader}
\centering
\scriptsize
\setlength{\tabcolsep}{4pt}
\begin{tabular}{l l cccccc}
\toprule
Retrieval & Row & T0 & T1 & T2 & T3 & T4 & All \\
\midrule
\multicolumn{8}{l}{\textit{DNV ($N=499$)}} \\
HippoRAG & strict & 66.0 & 66.0 & 42.0 & 34.3 & 29.0 & 47.5 \\
 & $p$ vs BM25 & 1.00 & 1.00 & 0.21 & 0.68 & 0.14 & 0.22 \\
 & $+a/{-b}$ & $+16/{-15}$ & $+14/{-13}$ & $+15/{-8}$ & $+10/{-13}$ & $+19/{-10}$ & $+74/{-59}$ \\
\addlinespace
BM25 top-10 & strict & 65.0 & 65.0 & 35.0 & 37.4 & 20.0 & 44.5 \\
\addlinespace
GraphRAG (local search) & strict & 49.0 & 36.0 & 20.0 & 20.2 & 6.0 & 26.3 \\
 & $p$ vs BM25 & 0.009 & $9{\times}10^{-6}$ & 0.014 & 0.006 & 0.0026 & $6.1{\times}10^{-13}$ \\
 & $+a/{-b}$ & $+9/{-25}$ & $+7/{-36}$ & $+9/{-24}$ & $+9/{-26}$ & $+3/{-17}$ & $+37/{-128}$ \\
\midrule
\multicolumn{8}{l}{\textit{Part~217 ($N=281$)}} \\
HippoRAG & strict & 78.3 & 72.9 & 38.0 & 26.8 & -- & 53.7 \\
 & $p$ vs BM25 & 0.18 & 0.79 & 0.035 & 0.24 & -- & 0.34 \\
 & $+a/{-b}$ & $+10/{-4}$ & $+8/{-6}$ & $+6/{-17}$ & $+6/{-12}$ & -- & $+30/{-39}$ \\
\addlinespace
BM25 top-10 & strict & 69.6 & 70.0 & 53.5 & 35.2 & -- & 56.9 \\
\addlinespace
GraphRAG (local search) & strict & 62.3 & 50.0 & 26.8 & 23.9 & -- & 40.6 \\
 & $p$ vs BM25 & 0.38 & 0.0026 & $5.5{\times}10^{-4}$ & 0.077 & -- & $6.7{\times}10^{-7}$ \\
 & $+a/{-b}$ & $+8/{-13}$ & $+3/{-17}$ & $+5/{-24}$ & $+4/{-12}$ & -- & $+20/{-66}$ \\
\bottomrule
\end{tabular}
\end{table}

\subsection{Rejected versus retained generation candidates}
\label{app:construct-rejected}

The generation confidence check rejected 169 of 681 DNV candidates, 162 of them at T2--T4. Table~\ref{tab:rejected} compares rejected candidates with released items within each tier, so that the tier skew of rejections does not drive the comparison. Rejected candidates reference tables more often at every tier except T3, where the shares are equal, whereas exception language is less frequent among rejected candidates than among released items at every tier. By question type, multi-hop navigation questions are rejected most often; formula-branch and gating-condition questions are rarely rejected, and edge-case and application-perspective questions never are. The released set therefore under-represents table-heavy deep-chain items but not exception- or condition-heavy ones.

\begin{table}[h]
\caption{DNV generation candidates rejected by the confidence check versus released items. Top: by tier; generated $-$ rejected $-$ released $=13$ candidates removed after the check (leak filter, trim, audit removal). Table / exception: share of candidates whose question, required facts, expected derivation or chain summary cite a numbered table (``Table~$n$'') / contain exception or alternative-provision language (\emph{unless}, \emph{except}, \emph{exempt(ion)}, \emph{provided that}, \emph{notwithstanding}, \emph{otherwise}, \emph{alternatively}, \emph{does not apply}, \emph{not applicable}, \emph{special case}, \emph{reduced}, \emph{waived}, \emph{instead of}, \emph{in lieu}), rejected vs released. The direction of the exception comparison holds with the narrower list \emph{unless}, \emph{except}, \emph{provided that}, \emph{notwithstanding}. T0/T1 shares rest on 2 and 5 rejected candidates. Bottom: rejection rate by question type.}
\label{tab:rejected}
\centering
\scriptsize
\setlength{\tabcolsep}{4pt}
\begin{tabular}{l cccc cc}
\toprule
Tier & Generated & Rejected (rate) & Released & & Table (\%) & Exception (\%) \\
\midrule
T0 & 103 & 2 (1.9\%) & 100 & & 50 vs 35 & 0 vs 32 \\
T1 & 108 & 5 (4.6\%) & 100 & & 80 vs 34 & 0 vs 22 \\
T2 & 164 & 63 (38.4\%) & 100 & & 57 vs 40 & 16 vs 28 \\
T3 & 152 & 51 (33.6\%) & 99 & & 53 vs 53 & 18 vs 25 \\
T4 & 154 & 48 (31.2\%) & 100 & & 67 vs 47 & 23 vs 34 \\
All & 681 & 169 (24.8\%) & 499 & & & \\
\bottomrule
\end{tabular}

\vspace{0.6em}
\begin{tabular}{l c}
\toprule
Question type & Rejected / generated \\
\midrule
Multi-hop navigation & 47/83 (56.6\%) \\
Cross-section lookup & 61/186 (32.8\%) \\
Cross-volume lookup & 46/153 (30.1\%) \\
Formula-branch selection & 7/85 (8.2\%) \\
Gating condition & 8/126 (6.3\%) \\
Application perspective & 0/29 (0\%) \\
Edge case & 0/18 (0\%) \\
Conditional logic within a section & 0/1 (0\%) \\
\bottomrule
\end{tabular}
\end{table}

\subsection{Hop-necessity audit}
\label{app:construct-hops}

We asked domain experts whether each hop of an item's gold chain is needed. The sample covers the tiers whose chains cross sections: tier-stratified leaderboard items, 20 per tier at DNV T2--T4 and 30 per tier at Part~217 T2--T3, giving 60 DNV items (112 hops) and 60 Part~217 items (132 hops). Each item was labelled by one expert: ship designers for DNV and finance reviewers for Part~217, all research-team members. The experts did not see model answers, judge verdicts, audit flags or tiers. For each hop, the expert read the scenario, the citing section and the referenced section, and assigned one label:
\begin{itemize}
\item \emph{necessary}: the referenced section can guide the reader to the right answer, or holds a condition that could change the judgement;
\item \emph{side part only}: the question uses the referenced section, but only for a part that does not change the final decision;
\item \emph{not necessary}: the referenced section cannot affect the judgement in any way;
\item \emph{cannot judge} (assigned to no hop).
\end{itemize}
The test for \emph{necessary} is whether a section could affect the outcome, not whether it alone determines it. We report counts with Wilson 95\% intervals.

Table~\ref{tab:hop-audit} reports two item-level measures: every hop necessary, and every hop necessary or needed for a side part. On both corpora, nearly every hop in the gold chains is used by the question: every hop is necessary or needed for a side part in 55/60 DNV items (91.7\%) and 52/60 Part~217 items (86.7\%). Fewer items have every hop bearing on the final decision: 24/60 on DNV (40.0\%) and 35/60 on Part~217 (58.3\%). Most of the remaining hops serve a side part of the question.

\begin{table}[h]
\caption{Hop-necessity audit by tier and corpus. ``Necessary'': every hop of the item labelled necessary. ``Nec.\ or side'': every hop labelled necessary or side part only. Percentages with Wilson 95\% intervals. Hops: counts labelled necessary / side part only / not necessary.}
\label{tab:hop-audit}
\centering
\scriptsize
\setlength{\tabcolsep}{4pt}
\begin{tabular}{l l c cc cc c}
\toprule
Corpus & Group & Items & \multicolumn{2}{c}{Necessary} & \multicolumn{2}{c}{Nec.\ or side} & Hops (nec / side / not) \\
\midrule
DNV & T2 & 20 & 12 & 60.0 [38.7, 78.1] & 17 & 85.0 [64.0, 94.8] & 22 / 8 / 3 \\
 & T3 & 20 & 7 & 35.0 [18.1, 56.7] & 19 & 95.0 [76.4, 99.1] & 14 / 12 / 1 \\
 & T4 & 20 & 5 & 25.0 [11.2, 46.9] & 19 & 95.0 [76.4, 99.1] & 34 / 17 / 1 \\
 & all & 60 & 24 & 40.0 [28.6, 52.6] & 55 & 91.7 [81.9, 96.4] & 70 / 37 / 5 \\
\midrule
Part~217 & T2 & 30 & 18 & 60.0 [42.3, 75.4] & 25 & 83.3 [66.4, 92.7] & 41 / 7 / 5 \\
 & T3 & 30 & 17 & 56.7 [39.2, 72.6] & 27 & 90.0 [74.4, 96.5] & 62 / 14 / 3 \\
 & all & 60 & 35 & 58.3 [45.7, 69.9] & 52 & 86.7 [75.8, 93.1] & 103 / 21 / 8 \\
\bottomrule
\end{tabular}
\end{table}

\section{Civil-law pilot: protocol and worked chains}
\label{app:civillaw}

\begin{table}[h]
\caption{Reference-graph construction on four civil codes: resolution accuracy on stratified samples verified by legal professionals (counts in Table~\ref{tab:civillaw-n}). Edge loss: share of true article-to-article edges lost to implicit-resolution errors.}
\label{tab:civillaw}
\centering
\footnotesize
\setlength{\tabcolsep}{5pt}
\begin{tabular}{l r c c c c}
\toprule
Code & Provisions & Implicit\,:\,numeric & Explicit correct & Implicit correct & Edge loss \\
\midrule
Japan & 836 & 4.1\,:\,1 & 100\% & 100\% & 0\% \\
Taiwan & 1{,}376 & 4.5\,:\,1 & 100\% & 97.7\% & 0\% \\
Spain & 1{,}915 & 2.8\,:\,1 & 100\% & 88.9\% & 0\% \\
Germany & 2{,}503 & 1.7\,:\,1 & 97.8\% & 80.3\% & 2.8\% \\
\midrule
Pooled & 6{,}630 & & 99.4\% & 91.6\% & 0.9\% \\
\bottomrule
\end{tabular}
\end{table}

\begin{table}[h]
\caption{Verification sample sizes and correct counts behind Table~\ref{tab:civillaw}.}
\label{tab:civillaw-n}
\centering
\scriptsize
\begin{tabular}{l cc cc}
\toprule
& \multicolumn{2}{c}{Explicit references} & \multicolumn{2}{c}{Implicit references} \\
\cmidrule(lr){2-3}\cmidrule(lr){4-5}
Code & Correct / sampled & Accuracy & Correct / sampled & Accuracy \\
\midrule
Japan & 45/45 & 100\% & 75/75 & 100\% \\
Taiwan & 44/44 & 100\% & 43/44 & 97.7\% \\
Spain & 45/45 & 100\% & 32/36 & 88.9\% \\
Germany & 44/45 & 97.8\% & 57/71 & 80.3\% \\
\midrule
Pooled & 178/179 & 99.4\% & 207/226 & 91.6\% \\
\bottomrule
\end{tabular}
\end{table}

\paragraph{Graph construction.} The four instruments are the Japanese Civil Code with the Act on Land and Building Leases, the Taiwanese Civil Code, the Spanish C\'odigo Civil and the German BGB, each in its government-published English edition. Edge loss in Table~\ref{tab:civillaw} is judged at article level, the granularity of graph nodes; judged at sentence level it is 1.8\% pooled (5.6\% for the BGB). Each code is parsed by a corpus-specific, deterministic parser that reads the instrument's structure (Book, Title, Article, paragraph) and its reference conventions; no model is used at any stage of extraction. Numeric citations resolve as in the released corpora. Implicit references resolve two classes of term against a document-derived index: \emph{declared terms}, which the code defines (``usufruct is a real right \dots''), and \emph{institutional terms}, which name a contract type or legal institution regulated by a specific provision (``lease'', ``gift contract''). Nodes are articles, so a mis-resolved sub-article descriptor either lands on the article its citation already names or becomes a self-loop, and a container-valued target (a whole Book or Title) is rejected before chain enumeration. Two legal professionals verified the resulting edges on a stratified sample of each code, judging only what refers to what (Table~\ref{tab:civillaw}); resolution errors concentrate in the sub-article descriptor class (``sentence~3'', ``subsection~(5)''), where the parser attached the pointer to its containing article rather than to the provision cited just before it.

\paragraph{A chain reachable only through a term (Louisiana Civil Code).} Louisiana is a U.S. civil-law jurisdiction whose English-language code is published by the state legislature, so every provision can be checked without translation. Art.~2716 reads: \emph{``A lease granted by a usufructuary terminates upon the termination of the usufruct. The lessor is liable to the lessee for any loss caused by such termination, if the lessor failed to disclose his status as a usufructuary.''} A generated item: a woman holding a usufruct over a New Orleans warehouse leases it to a storage company for ten years at \$4{,}000 a month, describing herself in the lease as ``the owner'', and dies six years in; the tenant claims the remaining four years against the bare owners. To apply Art.~2716 a model must first establish what a usufruct is, and that provision (Art.~535, a real right of limited duration on the property of another) sits 2{,}181 articles away, in a different Book of the code. The word \emph{usufruct} is the only address on that path; no citation appears along it, so a citation-following extractor cannot build the chain. With the definition established, the second sentence of Art.~2716 decides the case: the lease ends with the usufruct, and because the lessor described herself as the owner, the tenant's recourse lies against her estate, not the bare owners.

\paragraph{A mixed chain (PRC Civil Code).} An uncle gives his married niece a Beijing apartment worth RMB 3.2 million; the written document records the gift and her acceptance but says nothing about whether the apartment is hers alone, and on divorce her husband claims it as community property. Art.~1062 classifies property acquired during marriage as community property and cites Art.~1063 for the exceptions, among them property assigned to one spouse by a gift contract. Whether this document is such a contract is not settled in the Book on Marriage and Family; the definition is Art.~657, in the Book on Contracts. One hop follows a citation and the next follows a term.

\paragraph{End-to-end PRC pilot.} We generated 50 items from the PRC Civil Code with the unmodified pipeline and audited them with the locked v5d prompt, without retuning. Four practising lawyers and judges with PRC expertise reviewed all 50 items against the code. v5d marked at least one fact uncertain or incorrect on 9 of the 50 items (18\%); of the remaining 41, experts judged 35 (85\%, 95\% CI 72--93\%) usable exactly as generated, a complete census of that stratum. With judge and output budget held fixed, strict accuracy is 62\% (code in context) and 46\% (closed-book) for Sonnet 4.6, and 38\% and 30\% for GPT-5.4. The closed-book scores show that a widely reproduced civil code is partly answerable from memory, unlike the DNV rules (0\% closed-book, Appendix~\ref{app:closedbook}); this is why the legal domain is reported as a pilot of the construction method, with no leaderboard.

\end{document}